%% file: main.tex
\documentclass[10pt,twocolumn,letterpaper]{article}

\usepackage[pagenumbers]{cvpr}

\input{preamble}

\definecolor{cvprblue}{rgb}{0.21,0.49,0.74}
\usepackage[pagebackref,breaklinks,colorlinks,allcolors=cvprblue]{hyperref}

\title{Ithaca: Geometry-Aware 3D Memory\\for Revisiting Generated Worlds}

\author{%
  \href{https://openreview.net/profile?id=~Yingwei_Song1}{Yingwei Song}\textsuperscript{1}\qquad
  \href{https://openreview.net/profile?id=~Kelly_Peng1}{Kelly Peng}\qquad
  \href{https://openreview.net/profile?id=~Yuan_Gao57}{Yuan Gao}\qquad
  \href{https://openreview.net/profile?id=~James_Koppel1}{James Koppel}\\[2pt]
  \href{https://openreview.net/profile?id=~Justin_Krenz1}{Justin Krenz}\qquad
  \href{https://openreview.net/profile?id=~Li_Fuxin1}{Li Fuxin}\textsuperscript{2}\qquad
  \href{https://openreview.net/profile?id=~Huanrui_Yang1}{Huanrui Yang}\textsuperscript{1}\\[3pt]
  {\normalsize\textsuperscript{1}University of Arizona, USA\qquad
  \textsuperscript{2}Oregon State University, USA}%
}
\hypersetup{
  pdftitle={Ithaca: Geometry-Aware 3D Memory for Revisiting Generated Worlds},
  pdfauthor={Yingwei Song, Kelly Peng, Yuan Gao, James Koppel, Justin Krenz, Li Fuxin, Huanrui Yang}
}

\begin{document}
\input{fig/teaser} %
\input{sec/0_abstract}
\input{sec/1_intro}
\input{sec/2_related}
\input{sec/3_method}
\input{sec/4_benchmark}
\input{sec/5_experiments}

\input{sec/6_conclusion}
\input{sec/7_llm}
{
    \small
    \bibliographystyle{ieeenat_fullname}
    \bibliography{main}
}

\end{document}

%% file: preamble.tex
\usepackage{iftex}
\ifXeTeX
\usepackage[T1]{fontenc}
\fi
\usepackage{multirow}
\usepackage{tikz}
\usetikzlibrary{positioning,arrows.meta,fit,backgrounds,calc,shapes.misc,decorations.pathreplacing}
\usepackage{pgfplots}
\pgfplotsset{compat=1.18}
\usepackage{xspace}
\usepackage{colortbl}
\definecolor{p1}{RGB}{158,168,232}
\definecolor{p2}{RGB}{196,203,243}
\definecolor{p3}{RGB}{229,232,251}
\definecolor{acc}{RGB}{58,68,190}
\usepackage{bm}

\newif\ifshowdraft
\showdrafttrue
\ifshowdraft
  \newcommand{\todo}[1]{{\color{red}[#1]}}
  \newcommand{\tbd}[1][]{{\color{red}\textbf{TBD}}}
  \newcommand{\tbdfig}[1]{{\color{red}\scriptsize\textbf{PLACEHOLDER:} #1}}
\else
  \newcommand{\todo}[1]{}
  \newcommand{\tbd}[1][]{--}
  \newcommand{\tbdfig}[1]{}
\fi

\newcommand{\method}{Ithaca\xspace}            %
\newcommand{\bench}{Journey\xspace}            %
\newcommand{\vggto}{VGGT-$\Omega$\xspace}
\newcommand{\wan}{Wan2.2-TI2V-5B\xspace}
\newcommand{\funcam}{Wan2.2-Fun-Camera\xspace}

\newcommand{\psnrcov}{PSNR$_\mathrm{cov}$\xspace}

\newcommand{\psnrc}{PSNR$_\mathrm{C}$\xspace}
\newcommand{\lpipsc}{LPIPS$_\mathrm{C}$\xspace}
\newcommand{\std}[1]{{\tiny$\pm$#1}}  %

\newcommand{\degge}{${\geq}15^\circ$\xspace}
\newcommand{\dB}{\,dB\xspace}
\newcommand{\Mem}{\mathcal{M}}

\newcommand{\bx}{\mathbf{x}}
\newcommand{\bh}{\mathbf{h}}
\newcommand{\bc}{\mathbf{c}}

\newcommand{\bff}{\mathbf{f}}
\newcommand{\bp}{\mathbf{p}}

\definecolor{realc}{RGB}{31,138,110}
\definecolor{genc}{RGB}{196,106,18}
\definecolor{acc}{RGB}{47,79,179}
\definecolor{plan}{RGB}{120,120,120}

\usepackage{microtype}

%% file: fig/teaser.tex
\twocolumn[{%
\renewcommand\twocolumn[1][]{#1}%
\maketitle
\vspace{-1.6em}
\begin{center}
\captionsetup{type=figure}
\resizebox{\textwidth}{!}{%
\begin{tikzpicture}[x=1cm,y=1cm,font=\footnotesize,
  img/.style={inner sep=0pt,outer sep=0pt},
  lbl/.style={font=\scriptsize,inner sep=1pt,text=black!75}]
\node[lbl,anchor=south] at (7.775,0.02) {\textbf{input + camera path}};
\node[lbl,anchor=south] at (13.395,0.02) {\textbf{generated video}, frame bars match the color along the path};
\draw[black!45,densely dashed,rounded corners=4pt] (6.3,-1.3112810155799193) rectangle (9.25,0.0);
\node[img] at (6.9799999999999995,-0.6556405077899596) {\includegraphics[width=1.36cm,height=1.2812810155799195cm,keepaspectratio]{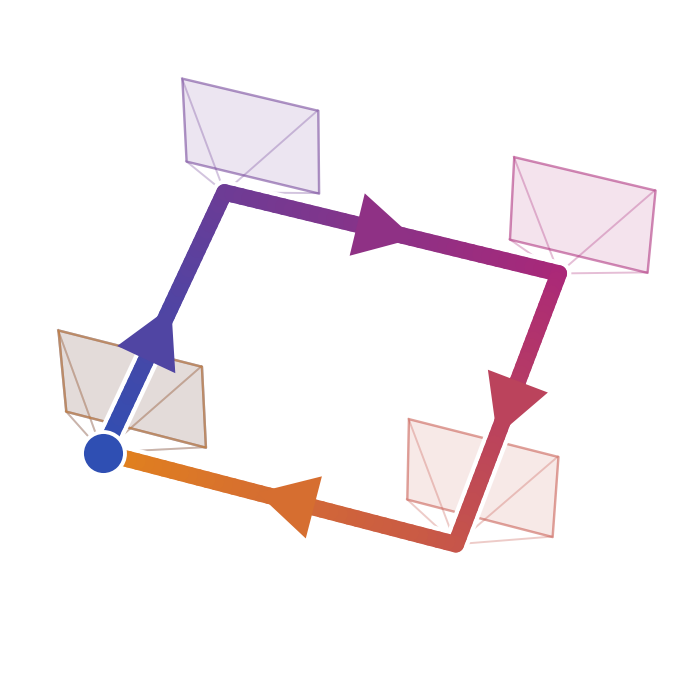}};
\node[img,anchor=east] at (9.18,-0.6556405077899596) {\includegraphics[width=1.5cm]{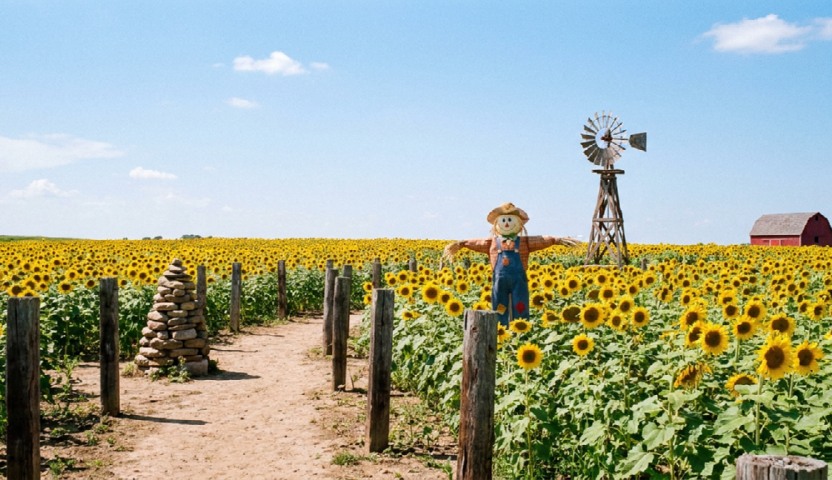}};
\node[font=\tiny,text=black!70,anchor=west,fill=white,inner sep=1pt] at (6.4399999999999995,0.0) {R2M};
\node[img,anchor=north west] at (9.33,0.0) {\includegraphics[width=2.013cm]{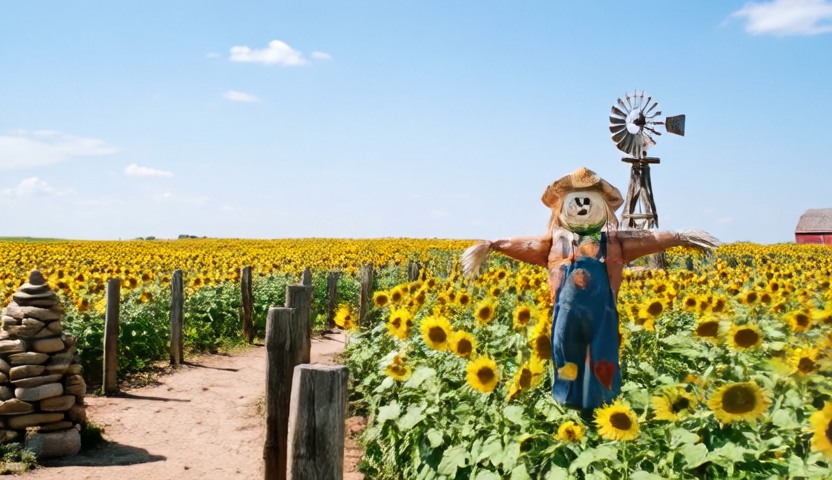}};
\fill[fill={rgb,255:red,108;green,60;blue,150}] (9.33,0.0) rectangle (11.343,-0.06);
\node[img,anchor=north west] at (11.3625,0.0) {\includegraphics[width=2.013cm]{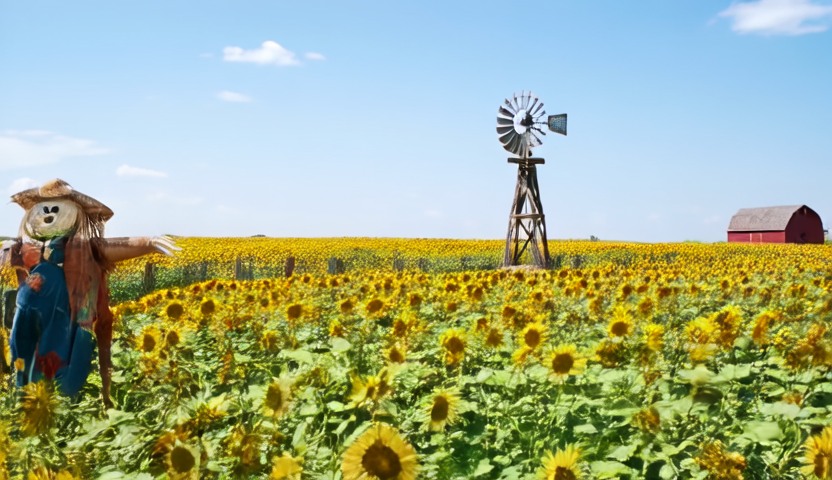}};
\fill[fill={rgb,255:red,170;green,40;blue,120}] (11.3625,0.0) rectangle (13.375,-0.06);
\node[img,anchor=north west] at (13.395,0.0) {\includegraphics[width=2.013cm]{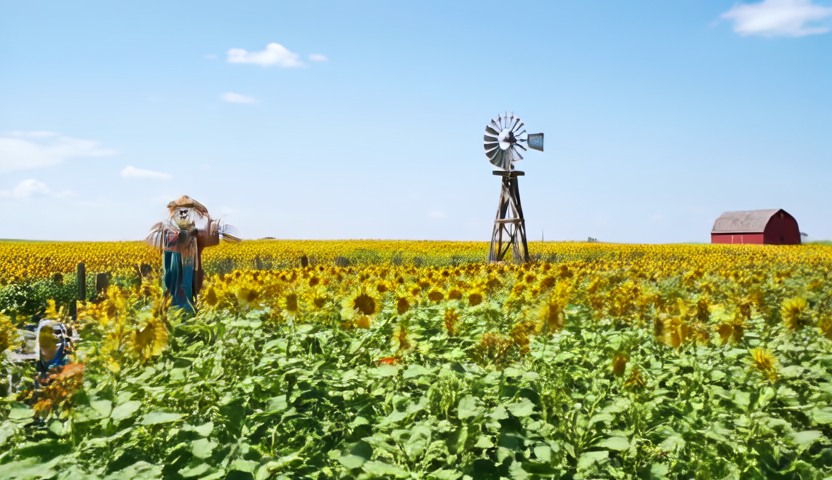}};
\fill[fill={rgb,255:red,191;green,74;blue,86}] (13.395,0.0) rectangle (15.408,-0.06);
\node[img,anchor=north west] at (15.4275,0.0) {\includegraphics[width=2.013cm]{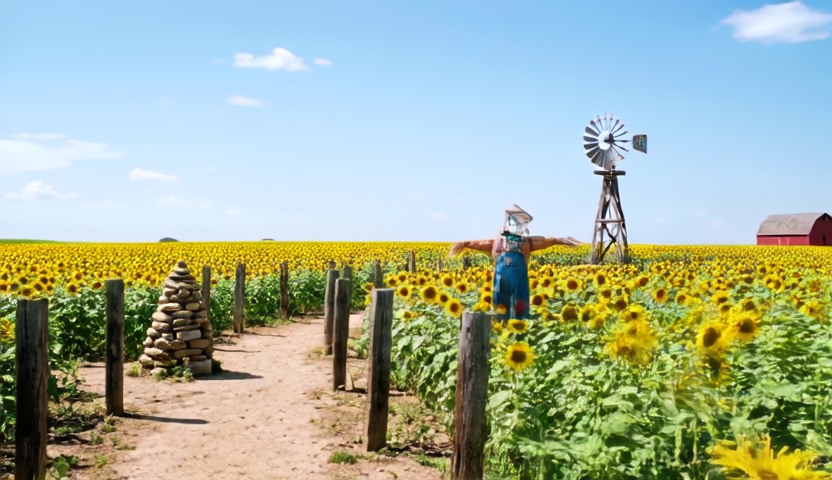}};
\fill[fill={rgb,255:red,226;green,130;blue,28}] (15.4275,0.0) rectangle (17.440,-0.06);
\fill[black] (9.33,-1.3312810155799193) rectangle (17.44,-1.1612810155799194);
\fill[white] (9.380,-1.2862810155799194) rectangle (9.450,-1.2062810155799193);
\fill[white] (9.526,-1.2862810155799194) rectangle (9.596,-1.2062810155799193);
\fill[white] (9.671,-1.2862810155799194) rectangle (9.741,-1.2062810155799193);
\fill[white] (9.817,-1.2862810155799194) rectangle (9.887,-1.2062810155799193);
\fill[white] (9.963,-1.2862810155799194) rectangle (10.033,-1.2062810155799193);
\fill[white] (10.108,-1.2862810155799194) rectangle (10.178,-1.2062810155799193);
\fill[white] (10.254,-1.2862810155799194) rectangle (10.324,-1.2062810155799193);
\fill[white] (10.399,-1.2862810155799194) rectangle (10.469,-1.2062810155799193);
\fill[white] (10.545,-1.2862810155799194) rectangle (10.615,-1.2062810155799193);
\fill[white] (10.691,-1.2862810155799194) rectangle (10.761,-1.2062810155799193);
\fill[white] (10.836,-1.2862810155799194) rectangle (10.906,-1.2062810155799193);
\fill[white] (10.982,-1.2862810155799194) rectangle (11.052,-1.2062810155799193);
\fill[white] (11.128,-1.2862810155799194) rectangle (11.198,-1.2062810155799193);
\fill[white] (11.273,-1.2862810155799194) rectangle (11.343,-1.2062810155799193);
\fill[white] (11.419,-1.2862810155799194) rectangle (11.489,-1.2062810155799193);
\fill[white] (11.565,-1.2862810155799194) rectangle (11.635,-1.2062810155799193);
\fill[white] (11.710,-1.2862810155799194) rectangle (11.780,-1.2062810155799193);
\fill[white] (11.856,-1.2862810155799194) rectangle (11.926,-1.2062810155799193);
\fill[white] (12.001,-1.2862810155799194) rectangle (12.071,-1.2062810155799193);
\fill[white] (12.147,-1.2862810155799194) rectangle (12.217,-1.2062810155799193);
\fill[white] (12.293,-1.2862810155799194) rectangle (12.363,-1.2062810155799193);
\fill[white] (12.438,-1.2862810155799194) rectangle (12.508,-1.2062810155799193);
\fill[white] (12.584,-1.2862810155799194) rectangle (12.654,-1.2062810155799193);
\fill[white] (12.730,-1.2862810155799194) rectangle (12.800,-1.2062810155799193);
\fill[white] (12.875,-1.2862810155799194) rectangle (12.945,-1.2062810155799193);
\fill[white] (13.021,-1.2862810155799194) rectangle (13.091,-1.2062810155799193);
\fill[white] (13.167,-1.2862810155799194) rectangle (13.237,-1.2062810155799193);
\fill[white] (13.312,-1.2862810155799194) rectangle (13.382,-1.2062810155799193);
\fill[white] (13.458,-1.2862810155799194) rectangle (13.528,-1.2062810155799193);
\fill[white] (13.603,-1.2862810155799194) rectangle (13.673,-1.2062810155799193);
\fill[white] (13.749,-1.2862810155799194) rectangle (13.819,-1.2062810155799193);
\fill[white] (13.895,-1.2862810155799194) rectangle (13.965,-1.2062810155799193);
\fill[white] (14.040,-1.2862810155799194) rectangle (14.110,-1.2062810155799193);
\fill[white] (14.186,-1.2862810155799194) rectangle (14.256,-1.2062810155799193);
\fill[white] (14.332,-1.2862810155799194) rectangle (14.402,-1.2062810155799193);
\fill[white] (14.477,-1.2862810155799194) rectangle (14.547,-1.2062810155799193);
\fill[white] (14.623,-1.2862810155799194) rectangle (14.693,-1.2062810155799193);
\fill[white] (14.769,-1.2862810155799194) rectangle (14.839,-1.2062810155799193);
\fill[white] (14.914,-1.2862810155799194) rectangle (14.984,-1.2062810155799193);
\fill[white] (15.060,-1.2862810155799194) rectangle (15.130,-1.2062810155799193);
\fill[white] (15.205,-1.2862810155799194) rectangle (15.275,-1.2062810155799193);
\fill[white] (15.351,-1.2862810155799194) rectangle (15.421,-1.2062810155799193);
\fill[white] (15.497,-1.2862810155799194) rectangle (15.567,-1.2062810155799193);
\fill[white] (15.642,-1.2862810155799194) rectangle (15.712,-1.2062810155799193);
\fill[white] (15.788,-1.2862810155799194) rectangle (15.858,-1.2062810155799193);
\fill[white] (15.934,-1.2862810155799194) rectangle (16.004,-1.2062810155799193);
\fill[white] (16.079,-1.2862810155799194) rectangle (16.149,-1.2062810155799193);
\fill[white] (16.225,-1.2862810155799194) rectangle (16.295,-1.2062810155799193);
\fill[white] (16.371,-1.2862810155799194) rectangle (16.441,-1.2062810155799193);
\fill[white] (16.516,-1.2862810155799194) rectangle (16.586,-1.2062810155799193);
\fill[white] (16.662,-1.2862810155799194) rectangle (16.732,-1.2062810155799193);
\fill[white] (16.807,-1.2862810155799194) rectangle (16.877,-1.2062810155799193);
\fill[white] (16.953,-1.2862810155799194) rectangle (17.023,-1.2062810155799193);
\fill[white] (17.099,-1.2862810155799194) rectangle (17.169,-1.2062810155799193);
\fill[white] (17.244,-1.2862810155799194) rectangle (17.314,-1.2062810155799193);
\draw[black!45,densely dashed,rounded corners=4pt] (6.3,-2.712562031159839) rectangle (9.25,-1.4012810155799194);
\node[img] at (6.9799999999999995,-2.0569215233698794) {\includegraphics[width=1.36cm,height=1.2812810155799195cm,keepaspectratio]{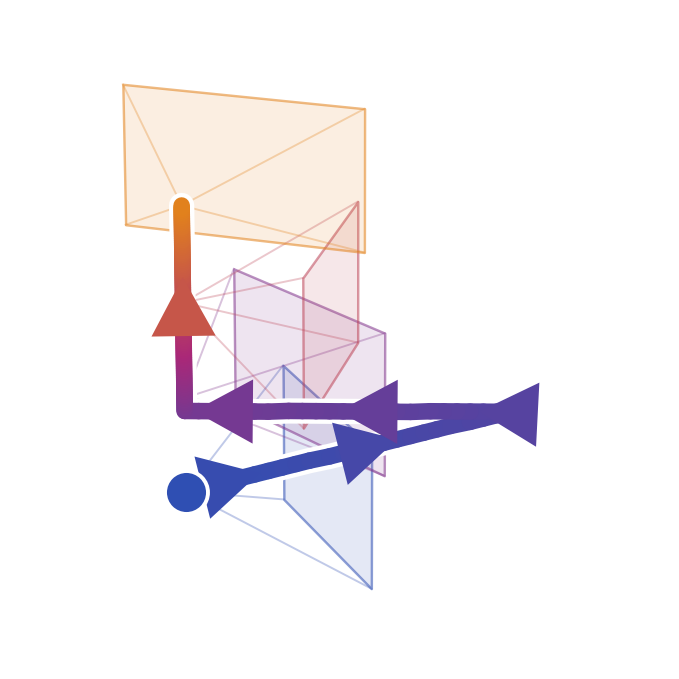}};
\node[img,anchor=east] at (9.18,-2.0569215233698794) {\includegraphics[width=1.5cm]{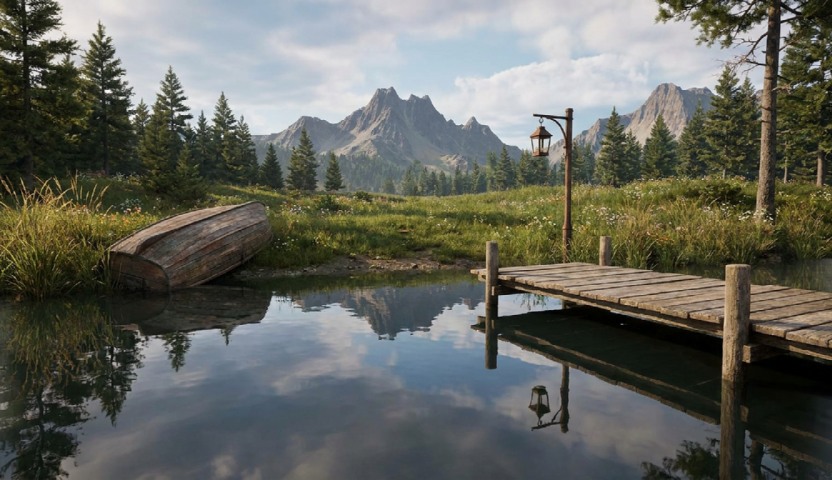}};
\node[font=\tiny,text=black!70,anchor=west,fill=white,inner sep=1pt] at (6.4399999999999995,-1.4012810155799194) {R2M};
\node[img,anchor=north west] at (9.33,-1.4012810155799194) {\includegraphics[width=2.013cm]{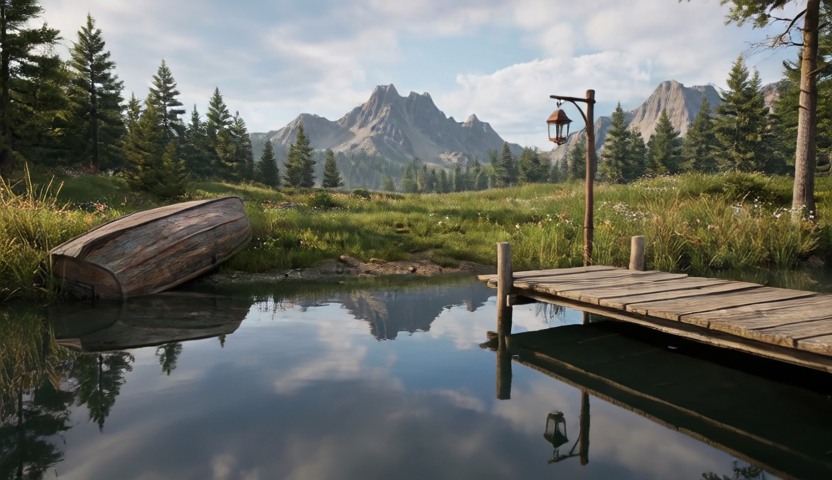}};
\fill[fill={rgb,255:red,96;green,63;blue,155}] (9.33,-1.4012810155799194) rectangle (11.343,-1.4612810155799194);
\node[img,anchor=north west] at (11.3625,-1.4012810155799194) {\includegraphics[width=2.013cm]{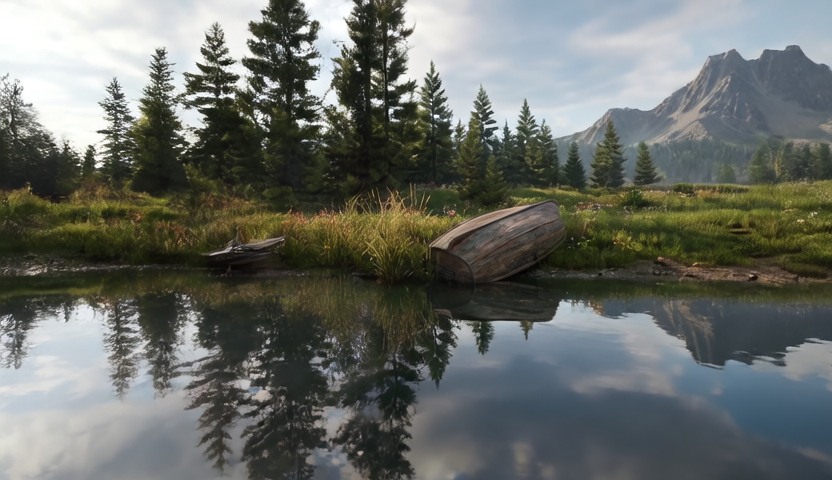}};
\fill[fill={rgb,255:red,145;green,48;blue,132}] (11.3625,-1.4012810155799194) rectangle (13.375,-1.4612810155799194);
\node[img,anchor=north west] at (13.395,-1.4012810155799194) {\includegraphics[width=2.013cm]{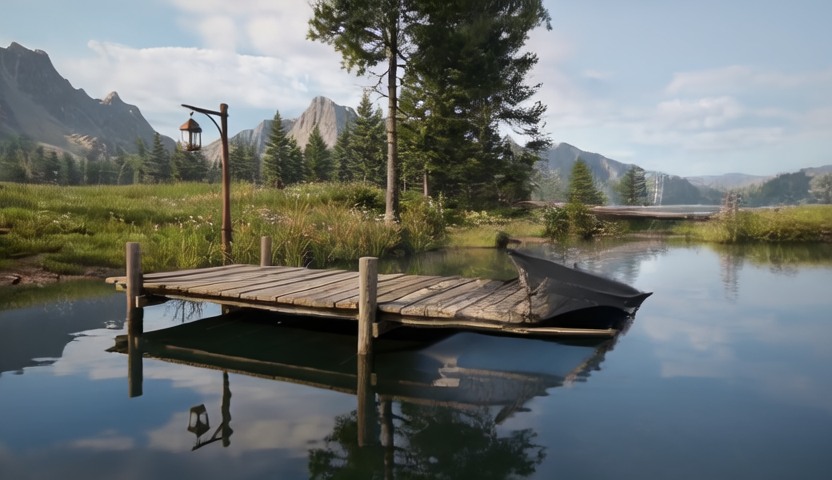}};
\fill[fill={rgb,255:red,192;green,76;blue,83}] (13.395,-1.4012810155799194) rectangle (15.408,-1.4612810155799194);
\node[img,anchor=north west] at (15.4275,-1.4012810155799194) {\includegraphics[width=2.013cm]{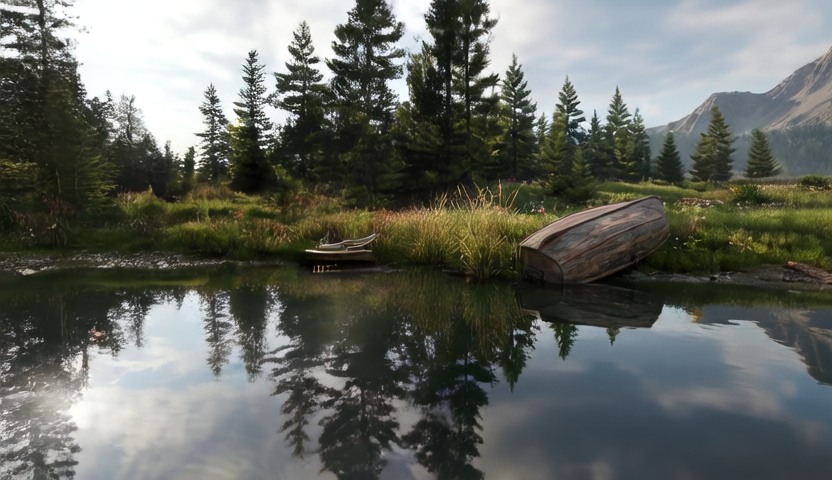}};
\fill[fill={rgb,255:red,226;green,130;blue,28}] (15.4275,-1.4012810155799194) rectangle (17.440,-1.4612810155799194);
\fill[black] (9.33,-2.732562031159839) rectangle (17.44,-2.562562031159839);
\fill[white] (9.380,-2.687562031159839) rectangle (9.450,-2.607562031159839);
\fill[white] (9.526,-2.687562031159839) rectangle (9.596,-2.607562031159839);
\fill[white] (9.671,-2.687562031159839) rectangle (9.741,-2.607562031159839);
\fill[white] (9.817,-2.687562031159839) rectangle (9.887,-2.607562031159839);
\fill[white] (9.963,-2.687562031159839) rectangle (10.033,-2.607562031159839);
\fill[white] (10.108,-2.687562031159839) rectangle (10.178,-2.607562031159839);
\fill[white] (10.254,-2.687562031159839) rectangle (10.324,-2.607562031159839);
\fill[white] (10.399,-2.687562031159839) rectangle (10.469,-2.607562031159839);
\fill[white] (10.545,-2.687562031159839) rectangle (10.615,-2.607562031159839);
\fill[white] (10.691,-2.687562031159839) rectangle (10.761,-2.607562031159839);
\fill[white] (10.836,-2.687562031159839) rectangle (10.906,-2.607562031159839);
\fill[white] (10.982,-2.687562031159839) rectangle (11.052,-2.607562031159839);
\fill[white] (11.128,-2.687562031159839) rectangle (11.198,-2.607562031159839);
\fill[white] (11.273,-2.687562031159839) rectangle (11.343,-2.607562031159839);
\fill[white] (11.419,-2.687562031159839) rectangle (11.489,-2.607562031159839);
\fill[white] (11.565,-2.687562031159839) rectangle (11.635,-2.607562031159839);
\fill[white] (11.710,-2.687562031159839) rectangle (11.780,-2.607562031159839);
\fill[white] (11.856,-2.687562031159839) rectangle (11.926,-2.607562031159839);
\fill[white] (12.001,-2.687562031159839) rectangle (12.071,-2.607562031159839);
\fill[white] (12.147,-2.687562031159839) rectangle (12.217,-2.607562031159839);
\fill[white] (12.293,-2.687562031159839) rectangle (12.363,-2.607562031159839);
\fill[white] (12.438,-2.687562031159839) rectangle (12.508,-2.607562031159839);
\fill[white] (12.584,-2.687562031159839) rectangle (12.654,-2.607562031159839);
\fill[white] (12.730,-2.687562031159839) rectangle (12.800,-2.607562031159839);
\fill[white] (12.875,-2.687562031159839) rectangle (12.945,-2.607562031159839);
\fill[white] (13.021,-2.687562031159839) rectangle (13.091,-2.607562031159839);
\fill[white] (13.167,-2.687562031159839) rectangle (13.237,-2.607562031159839);
\fill[white] (13.312,-2.687562031159839) rectangle (13.382,-2.607562031159839);
\fill[white] (13.458,-2.687562031159839) rectangle (13.528,-2.607562031159839);
\fill[white] (13.603,-2.687562031159839) rectangle (13.673,-2.607562031159839);
\fill[white] (13.749,-2.687562031159839) rectangle (13.819,-2.607562031159839);
\fill[white] (13.895,-2.687562031159839) rectangle (13.965,-2.607562031159839);
\fill[white] (14.040,-2.687562031159839) rectangle (14.110,-2.607562031159839);
\fill[white] (14.186,-2.687562031159839) rectangle (14.256,-2.607562031159839);
\fill[white] (14.332,-2.687562031159839) rectangle (14.402,-2.607562031159839);
\fill[white] (14.477,-2.687562031159839) rectangle (14.547,-2.607562031159839);
\fill[white] (14.623,-2.687562031159839) rectangle (14.693,-2.607562031159839);
\fill[white] (14.769,-2.687562031159839) rectangle (14.839,-2.607562031159839);
\fill[white] (14.914,-2.687562031159839) rectangle (14.984,-2.607562031159839);
\fill[white] (15.060,-2.687562031159839) rectangle (15.130,-2.607562031159839);
\fill[white] (15.205,-2.687562031159839) rectangle (15.275,-2.607562031159839);
\fill[white] (15.351,-2.687562031159839) rectangle (15.421,-2.607562031159839);
\fill[white] (15.497,-2.687562031159839) rectangle (15.567,-2.607562031159839);
\fill[white] (15.642,-2.687562031159839) rectangle (15.712,-2.607562031159839);
\fill[white] (15.788,-2.687562031159839) rectangle (15.858,-2.607562031159839);
\fill[white] (15.934,-2.687562031159839) rectangle (16.004,-2.607562031159839);
\fill[white] (16.079,-2.687562031159839) rectangle (16.149,-2.607562031159839);
\fill[white] (16.225,-2.687562031159839) rectangle (16.295,-2.607562031159839);
\fill[white] (16.371,-2.687562031159839) rectangle (16.441,-2.607562031159839);
\fill[white] (16.516,-2.687562031159839) rectangle (16.586,-2.607562031159839);
\fill[white] (16.662,-2.687562031159839) rectangle (16.732,-2.607562031159839);
\fill[white] (16.807,-2.687562031159839) rectangle (16.877,-2.607562031159839);
\fill[white] (16.953,-2.687562031159839) rectangle (17.023,-2.607562031159839);
\fill[white] (17.099,-2.687562031159839) rectangle (17.169,-2.607562031159839);
\fill[white] (17.244,-2.687562031159839) rectangle (17.314,-2.607562031159839);
\draw[black!45,densely dashed,rounded corners=4pt] (6.3,-4.113843046739758) rectangle (9.25,-2.8025620311598387);
\node[img] at (6.9799999999999995,-3.4582025389497986) {\includegraphics[width=1.36cm,height=1.2812810155799195cm,keepaspectratio]{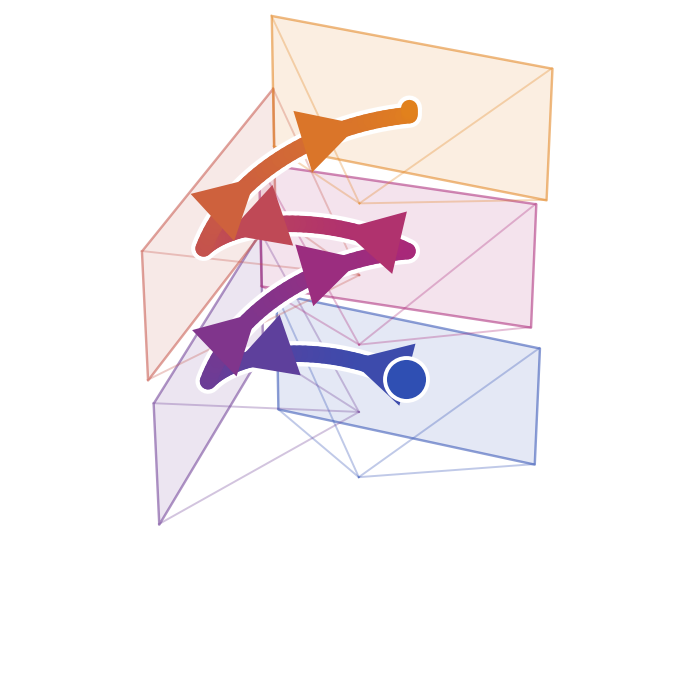}};
\node[img,anchor=east] at (9.18,-3.4582025389497986) {\includegraphics[width=1.5cm]{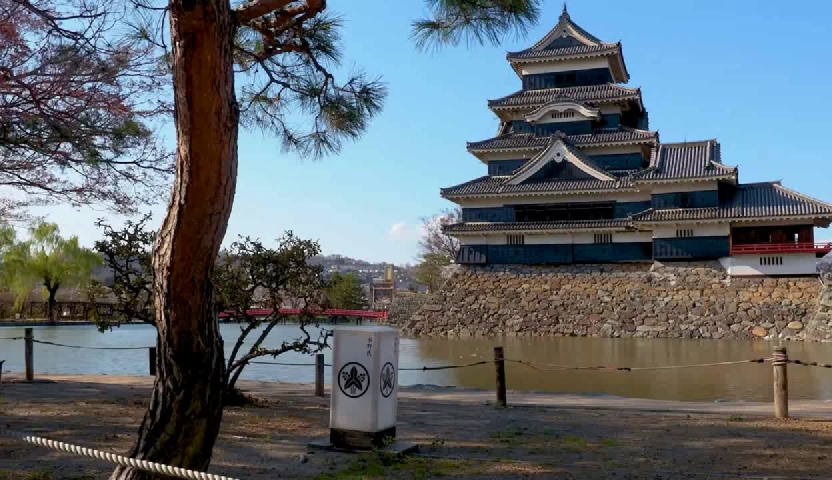}};
\node[font=\tiny,text=black!70,anchor=west,fill=white,inner sep=1pt] at (6.4399999999999995,-2.8025620311598387) {WMB};
\node[img,anchor=north west] at (9.33,-2.8025620311598387) {\includegraphics[width=2.013cm]{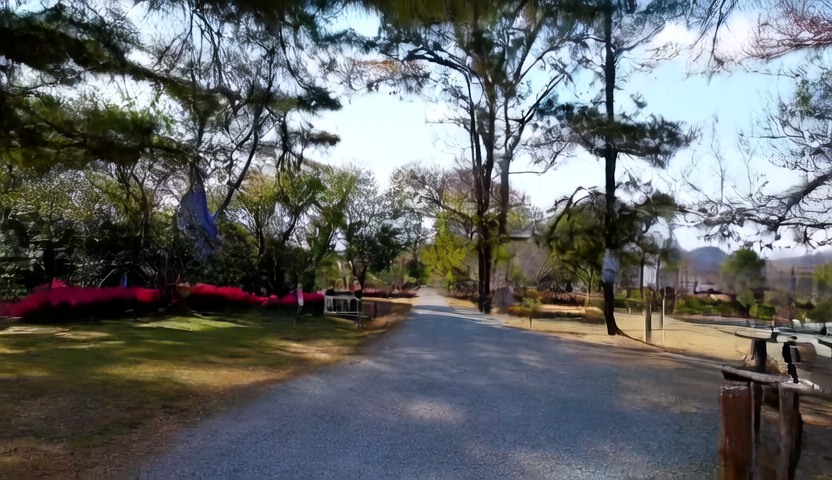}};
\fill[fill={rgb,255:red,93;green,64;blue,157}] (9.33,-2.8025620311598387) rectangle (11.343,-2.8625620311598388);
\node[img,anchor=north west] at (11.3625,-2.8025620311598387) {\includegraphics[width=2.013cm]{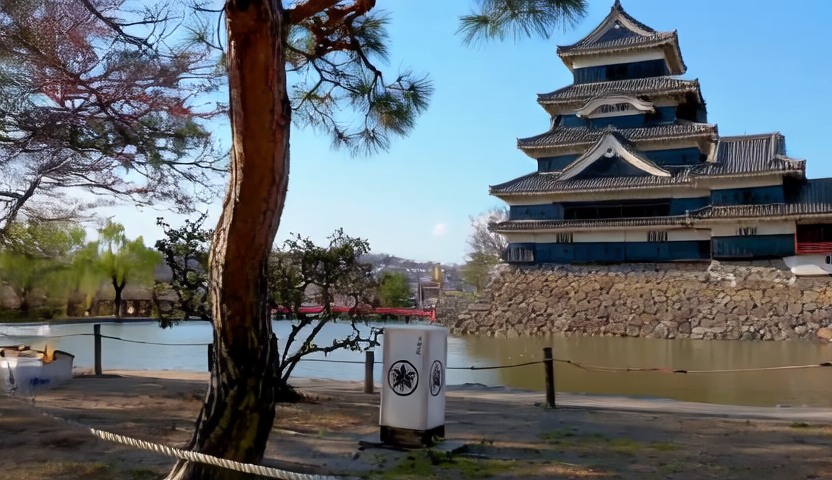}};
\fill[fill={rgb,255:red,170;green,40;blue,120}] (11.3625,-2.8025620311598387) rectangle (13.375,-2.8625620311598388);
\node[img,anchor=north west] at (13.395,-2.8025620311598387) {\includegraphics[width=2.013cm]{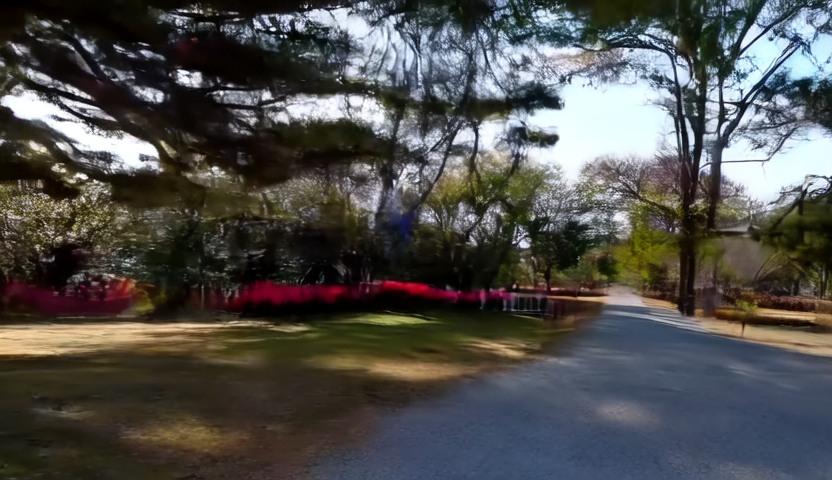}};
\fill[fill={rgb,255:red,198;green,85;blue,74}] (13.395,-2.8025620311598387) rectangle (15.408,-2.8625620311598388);
\node[img,anchor=north west] at (15.4275,-2.8025620311598387) {\includegraphics[width=2.013cm]{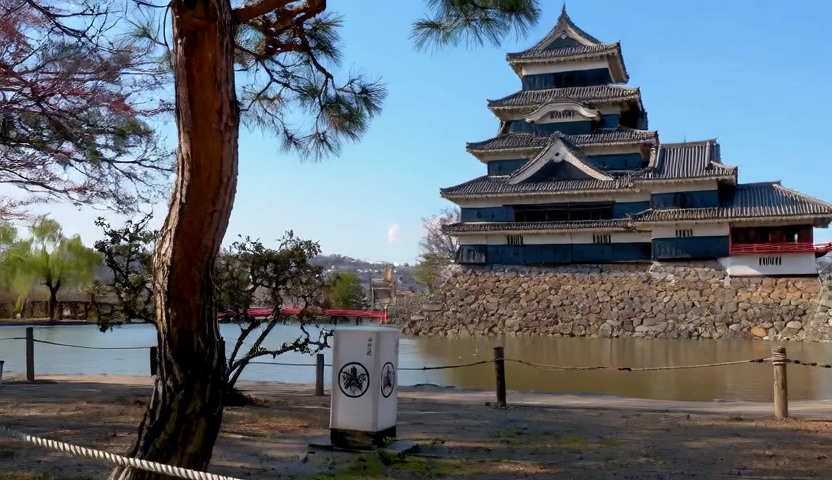}};
\fill[fill={rgb,255:red,226;green,130;blue,28}] (15.4275,-2.8025620311598387) rectangle (17.440,-2.8625620311598388);
\fill[black] (9.33,-4.133843046739758) rectangle (17.44,-3.963843046739758);
\fill[white] (9.380,-4.088843046739758) rectangle (9.450,-4.008843046739758);
\fill[white] (9.526,-4.088843046739758) rectangle (9.596,-4.008843046739758);
\fill[white] (9.671,-4.088843046739758) rectangle (9.741,-4.008843046739758);
\fill[white] (9.817,-4.088843046739758) rectangle (9.887,-4.008843046739758);
\fill[white] (9.963,-4.088843046739758) rectangle (10.033,-4.008843046739758);
\fill[white] (10.108,-4.088843046739758) rectangle (10.178,-4.008843046739758);
\fill[white] (10.254,-4.088843046739758) rectangle (10.324,-4.008843046739758);
\fill[white] (10.399,-4.088843046739758) rectangle (10.469,-4.008843046739758);
\fill[white] (10.545,-4.088843046739758) rectangle (10.615,-4.008843046739758);
\fill[white] (10.691,-4.088843046739758) rectangle (10.761,-4.008843046739758);
\fill[white] (10.836,-4.088843046739758) rectangle (10.906,-4.008843046739758);
\fill[white] (10.982,-4.088843046739758) rectangle (11.052,-4.008843046739758);
\fill[white] (11.128,-4.088843046739758) rectangle (11.198,-4.008843046739758);
\fill[white] (11.273,-4.088843046739758) rectangle (11.343,-4.008843046739758);
\fill[white] (11.419,-4.088843046739758) rectangle (11.489,-4.008843046739758);
\fill[white] (11.565,-4.088843046739758) rectangle (11.635,-4.008843046739758);
\fill[white] (11.710,-4.088843046739758) rectangle (11.780,-4.008843046739758);
\fill[white] (11.856,-4.088843046739758) rectangle (11.926,-4.008843046739758);
\fill[white] (12.001,-4.088843046739758) rectangle (12.071,-4.008843046739758);
\fill[white] (12.147,-4.088843046739758) rectangle (12.217,-4.008843046739758);
\fill[white] (12.293,-4.088843046739758) rectangle (12.363,-4.008843046739758);
\fill[white] (12.438,-4.088843046739758) rectangle (12.508,-4.008843046739758);
\fill[white] (12.584,-4.088843046739758) rectangle (12.654,-4.008843046739758);
\fill[white] (12.730,-4.088843046739758) rectangle (12.800,-4.008843046739758);
\fill[white] (12.875,-4.088843046739758) rectangle (12.945,-4.008843046739758);
\fill[white] (13.021,-4.088843046739758) rectangle (13.091,-4.008843046739758);
\fill[white] (13.167,-4.088843046739758) rectangle (13.237,-4.008843046739758);
\fill[white] (13.312,-4.088843046739758) rectangle (13.382,-4.008843046739758);
\fill[white] (13.458,-4.088843046739758) rectangle (13.528,-4.008843046739758);
\fill[white] (13.603,-4.088843046739758) rectangle (13.673,-4.008843046739758);
\fill[white] (13.749,-4.088843046739758) rectangle (13.819,-4.008843046739758);
\fill[white] (13.895,-4.088843046739758) rectangle (13.965,-4.008843046739758);
\fill[white] (14.040,-4.088843046739758) rectangle (14.110,-4.008843046739758);
\fill[white] (14.186,-4.088843046739758) rectangle (14.256,-4.008843046739758);
\fill[white] (14.332,-4.088843046739758) rectangle (14.402,-4.008843046739758);
\fill[white] (14.477,-4.088843046739758) rectangle (14.547,-4.008843046739758);
\fill[white] (14.623,-4.088843046739758) rectangle (14.693,-4.008843046739758);
\fill[white] (14.769,-4.088843046739758) rectangle (14.839,-4.008843046739758);
\fill[white] (14.914,-4.088843046739758) rectangle (14.984,-4.008843046739758);
\fill[white] (15.060,-4.088843046739758) rectangle (15.130,-4.008843046739758);
\fill[white] (15.205,-4.088843046739758) rectangle (15.275,-4.008843046739758);
\fill[white] (15.351,-4.088843046739758) rectangle (15.421,-4.008843046739758);
\fill[white] (15.497,-4.088843046739758) rectangle (15.567,-4.008843046739758);
\fill[white] (15.642,-4.088843046739758) rectangle (15.712,-4.008843046739758);
\fill[white] (15.788,-4.088843046739758) rectangle (15.858,-4.008843046739758);
\fill[white] (15.934,-4.088843046739758) rectangle (16.004,-4.008843046739758);
\fill[white] (16.079,-4.088843046739758) rectangle (16.149,-4.008843046739758);
\fill[white] (16.225,-4.088843046739758) rectangle (16.295,-4.008843046739758);
\fill[white] (16.371,-4.088843046739758) rectangle (16.441,-4.008843046739758);
\fill[white] (16.516,-4.088843046739758) rectangle (16.586,-4.008843046739758);
\fill[white] (16.662,-4.088843046739758) rectangle (16.732,-4.008843046739758);
\fill[white] (16.807,-4.088843046739758) rectangle (16.877,-4.008843046739758);
\fill[white] (16.953,-4.088843046739758) rectangle (17.023,-4.008843046739758);
\fill[white] (17.099,-4.088843046739758) rectangle (17.169,-4.008843046739758);
\fill[white] (17.244,-4.088843046739758) rectangle (17.314,-4.008843046739758);
\draw[black!45,densely dashed,rounded corners=4pt] (6.3,-5.5151240623196776) rectangle (9.25,-4.203843046739758);
\node[img] at (6.9799999999999995,-4.859483554529718) {\includegraphics[width=1.36cm,height=1.2812810155799195cm,keepaspectratio]{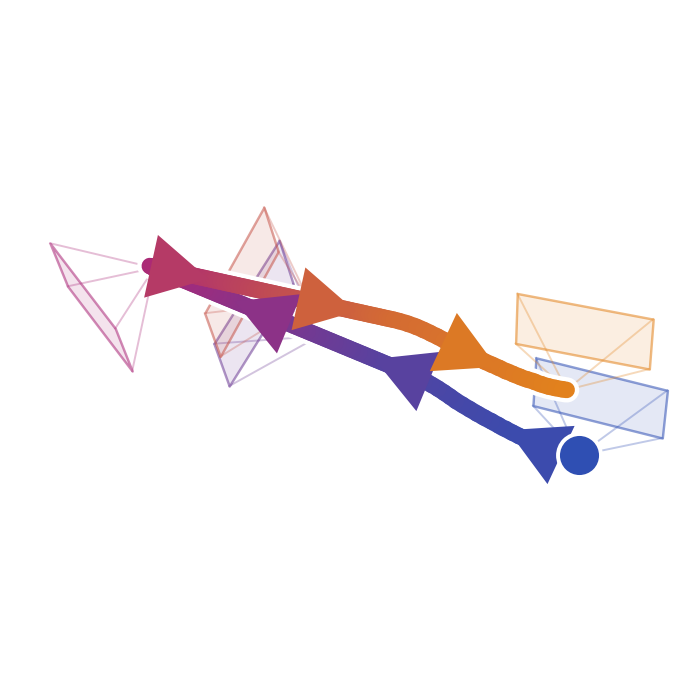}};
\node[img,anchor=east] at (9.18,-4.859483554529718) {\includegraphics[width=1.5cm]{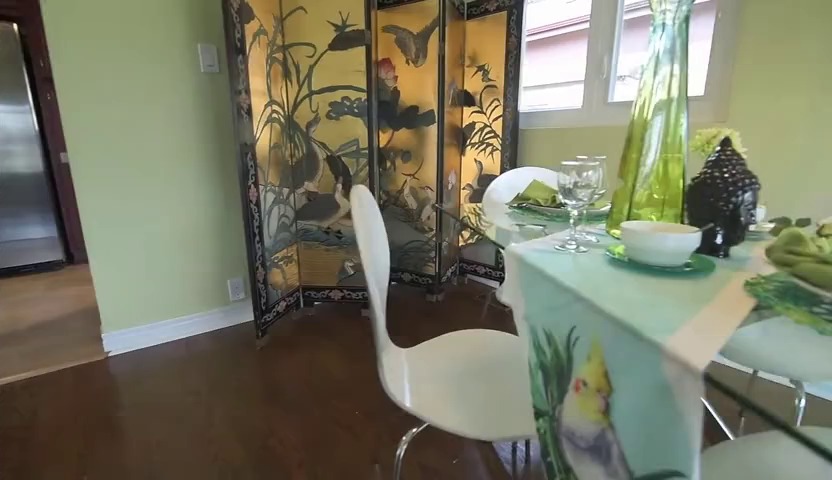}};
\node[font=\tiny,text=black!70,anchor=west,fill=white,inner sep=1pt] at (6.4399999999999995,-4.203843046739758) {Journey};
\node[img,anchor=north west] at (9.33,-4.203843046739758) {\includegraphics[width=2.013cm]{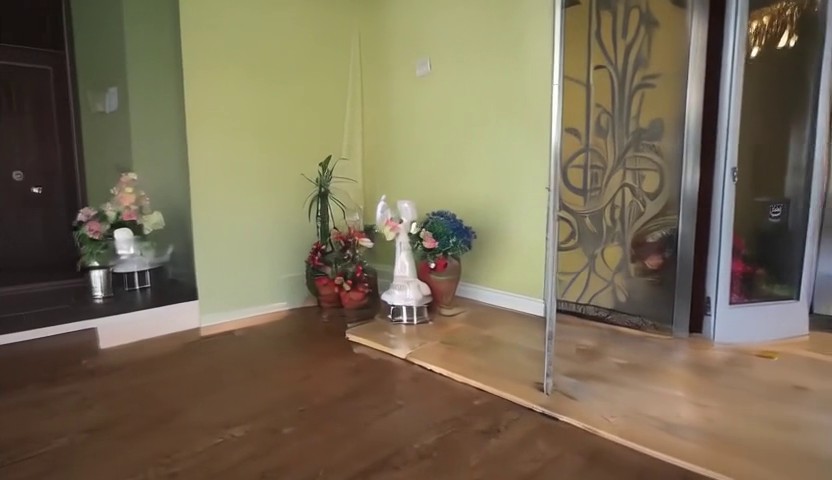}};
\fill[fill={rgb,255:red,110;green,59;blue,149}] (9.33,-4.203843046739758) rectangle (11.343,-4.2638430467397574);
\node[img,anchor=north west] at (11.3625,-4.203843046739758) {\includegraphics[width=2.013cm]{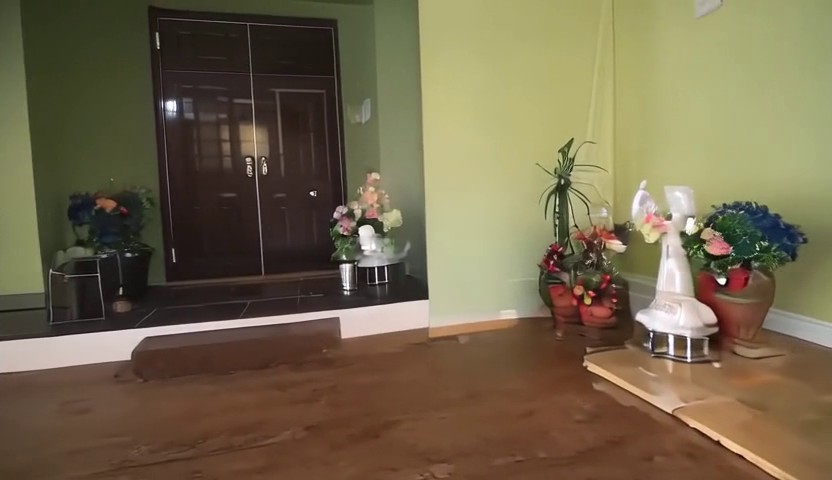}};
\fill[fill={rgb,255:red,144;green,48;blue,133}] (11.3625,-4.203843046739758) rectangle (13.375,-4.2638430467397574);
\node[img,anchor=north west] at (13.395,-4.203843046739758) {\includegraphics[width=2.013cm]{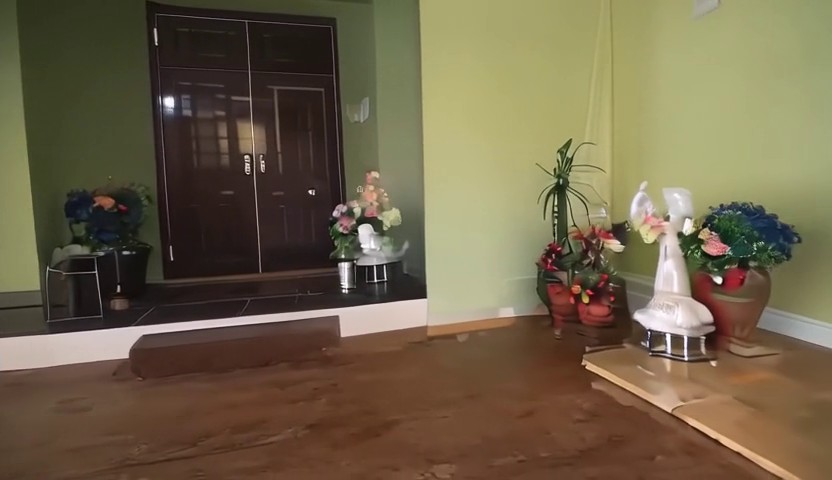}};
\fill[fill={rgb,255:red,183;green,62;blue,98}] (13.395,-4.203843046739758) rectangle (15.408,-4.2638430467397574);
\node[img,anchor=north west] at (15.4275,-4.203843046739758) {\includegraphics[width=2.013cm]{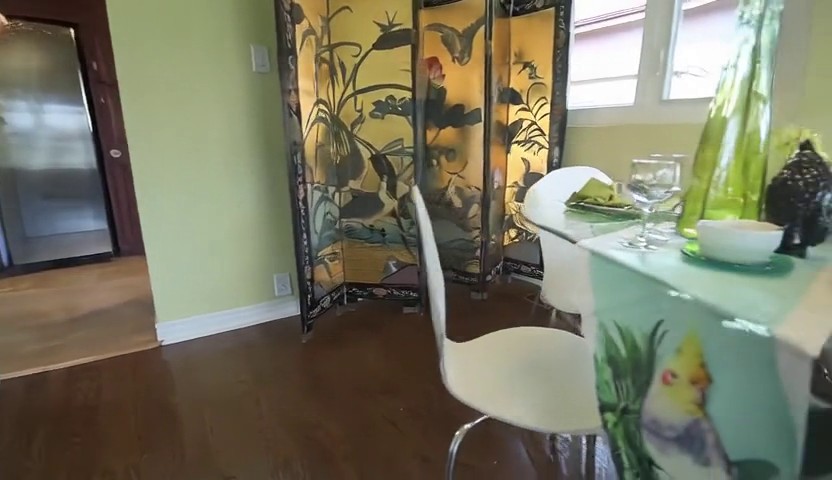}};
\fill[fill={rgb,255:red,226;green,130;blue,28}] (15.4275,-4.203843046739758) rectangle (17.440,-4.2638430467397574);
\fill[black] (9.33,-5.535124062319677) rectangle (17.44,-5.365124062319677);
\fill[white] (9.380,-5.490124062319677) rectangle (9.450,-5.410124062319677);
\fill[white] (9.526,-5.490124062319677) rectangle (9.596,-5.410124062319677);
\fill[white] (9.671,-5.490124062319677) rectangle (9.741,-5.410124062319677);
\fill[white] (9.817,-5.490124062319677) rectangle (9.887,-5.410124062319677);
\fill[white] (9.963,-5.490124062319677) rectangle (10.033,-5.410124062319677);
\fill[white] (10.108,-5.490124062319677) rectangle (10.178,-5.410124062319677);
\fill[white] (10.254,-5.490124062319677) rectangle (10.324,-5.410124062319677);
\fill[white] (10.399,-5.490124062319677) rectangle (10.469,-5.410124062319677);
\fill[white] (10.545,-5.490124062319677) rectangle (10.615,-5.410124062319677);
\fill[white] (10.691,-5.490124062319677) rectangle (10.761,-5.410124062319677);
\fill[white] (10.836,-5.490124062319677) rectangle (10.906,-5.410124062319677);
\fill[white] (10.982,-5.490124062319677) rectangle (11.052,-5.410124062319677);
\fill[white] (11.128,-5.490124062319677) rectangle (11.198,-5.410124062319677);
\fill[white] (11.273,-5.490124062319677) rectangle (11.343,-5.410124062319677);
\fill[white] (11.419,-5.490124062319677) rectangle (11.489,-5.410124062319677);
\fill[white] (11.565,-5.490124062319677) rectangle (11.635,-5.410124062319677);
\fill[white] (11.710,-5.490124062319677) rectangle (11.780,-5.410124062319677);
\fill[white] (11.856,-5.490124062319677) rectangle (11.926,-5.410124062319677);
\fill[white] (12.001,-5.490124062319677) rectangle (12.071,-5.410124062319677);
\fill[white] (12.147,-5.490124062319677) rectangle (12.217,-5.410124062319677);
\fill[white] (12.293,-5.490124062319677) rectangle (12.363,-5.410124062319677);
\fill[white] (12.438,-5.490124062319677) rectangle (12.508,-5.410124062319677);
\fill[white] (12.584,-5.490124062319677) rectangle (12.654,-5.410124062319677);
\fill[white] (12.730,-5.490124062319677) rectangle (12.800,-5.410124062319677);
\fill[white] (12.875,-5.490124062319677) rectangle (12.945,-5.410124062319677);
\fill[white] (13.021,-5.490124062319677) rectangle (13.091,-5.410124062319677);
\fill[white] (13.167,-5.490124062319677) rectangle (13.237,-5.410124062319677);
\fill[white] (13.312,-5.490124062319677) rectangle (13.382,-5.410124062319677);
\fill[white] (13.458,-5.490124062319677) rectangle (13.528,-5.410124062319677);
\fill[white] (13.603,-5.490124062319677) rectangle (13.673,-5.410124062319677);
\fill[white] (13.749,-5.490124062319677) rectangle (13.819,-5.410124062319677);
\fill[white] (13.895,-5.490124062319677) rectangle (13.965,-5.410124062319677);
\fill[white] (14.040,-5.490124062319677) rectangle (14.110,-5.410124062319677);
\fill[white] (14.186,-5.490124062319677) rectangle (14.256,-5.410124062319677);
\fill[white] (14.332,-5.490124062319677) rectangle (14.402,-5.410124062319677);
\fill[white] (14.477,-5.490124062319677) rectangle (14.547,-5.410124062319677);
\fill[white] (14.623,-5.490124062319677) rectangle (14.693,-5.410124062319677);
\fill[white] (14.769,-5.490124062319677) rectangle (14.839,-5.410124062319677);
\fill[white] (14.914,-5.490124062319677) rectangle (14.984,-5.410124062319677);
\fill[white] (15.060,-5.490124062319677) rectangle (15.130,-5.410124062319677);
\fill[white] (15.205,-5.490124062319677) rectangle (15.275,-5.410124062319677);
\fill[white] (15.351,-5.490124062319677) rectangle (15.421,-5.410124062319677);
\fill[white] (15.497,-5.490124062319677) rectangle (15.567,-5.410124062319677);
\fill[white] (15.642,-5.490124062319677) rectangle (15.712,-5.410124062319677);
\fill[white] (15.788,-5.490124062319677) rectangle (15.858,-5.410124062319677);
\fill[white] (15.934,-5.490124062319677) rectangle (16.004,-5.410124062319677);
\fill[white] (16.079,-5.490124062319677) rectangle (16.149,-5.410124062319677);
\fill[white] (16.225,-5.490124062319677) rectangle (16.295,-5.410124062319677);
\fill[white] (16.371,-5.490124062319677) rectangle (16.441,-5.410124062319677);
\fill[white] (16.516,-5.490124062319677) rectangle (16.586,-5.410124062319677);
\fill[white] (16.662,-5.490124062319677) rectangle (16.732,-5.410124062319677);
\fill[white] (16.807,-5.490124062319677) rectangle (16.877,-5.410124062319677);
\fill[white] (16.953,-5.490124062319677) rectangle (17.023,-5.410124062319677);
\fill[white] (17.099,-5.490124062319677) rectangle (17.169,-5.410124062319677);
\fill[white] (17.244,-5.490124062319677) rectangle (17.314,-5.410124062319677);
\node[img,anchor=south west] at (0,-4.640) {\reflectbox{\includegraphics[width=6.1cm]{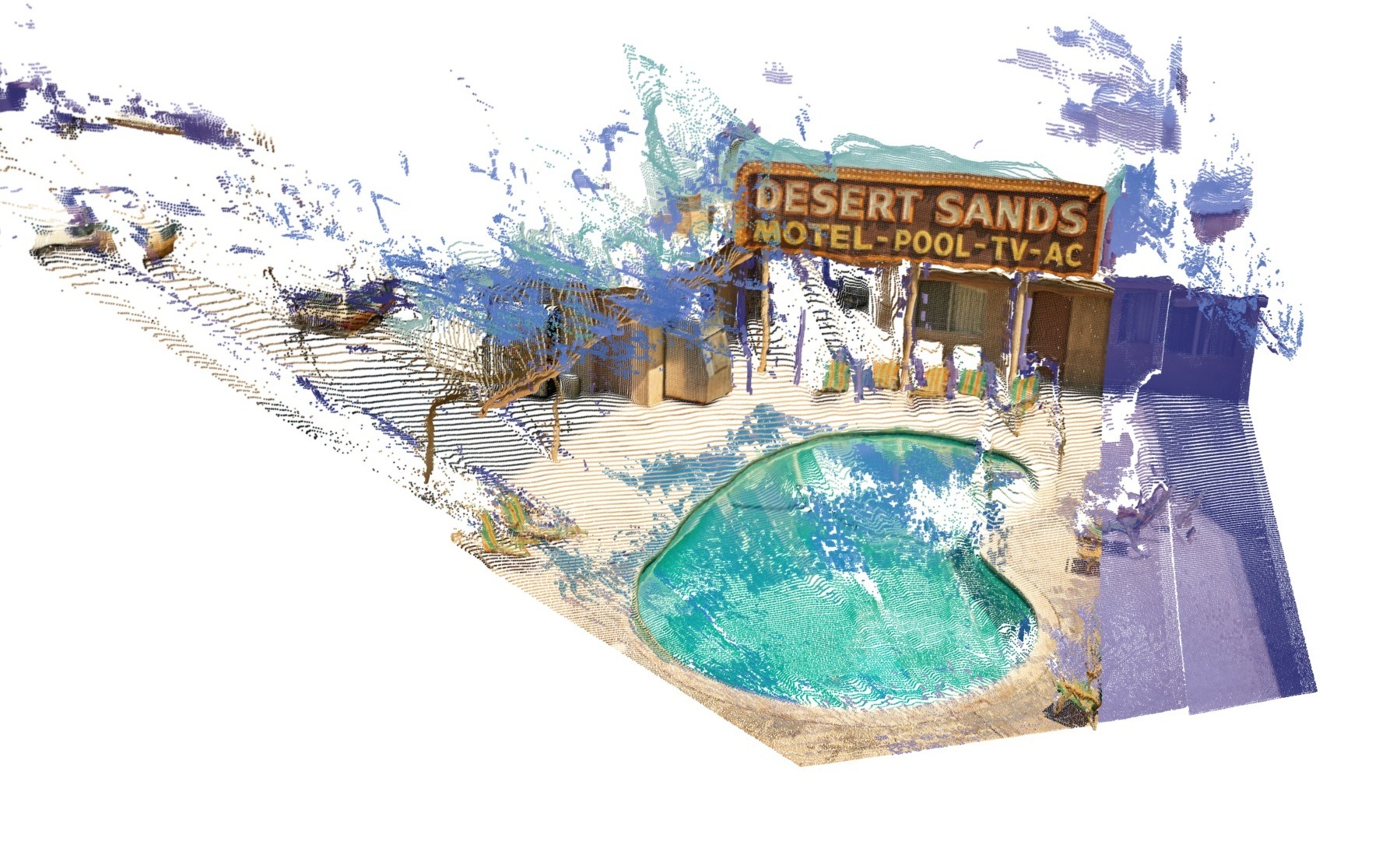}}};
\draw[white,line width=2.8pt,line cap=round] (1.272,-4.602) -- (1.298,-4.572) -- (1.325,-4.542) -- (1.350,-4.513) -- (1.376,-4.484) -- (1.401,-4.455) -- (1.426,-4.427) -- (1.450,-4.399) -- (1.474,-4.372) -- (1.497,-4.345) -- (1.521,-4.319) -- (1.544,-4.293) -- (1.566,-4.267) -- (1.588,-4.242) -- (1.610,-4.217) -- (1.632,-4.192) -- (1.653,-4.168) -- (1.674,-4.144) -- (1.695,-4.121) -- (1.715,-4.098) -- (1.735,-4.075) -- (1.755,-4.052) -- (1.775,-4.030) -- (1.794,-4.008) -- (1.813,-3.986) -- (1.832,-3.965) -- (1.851,-3.944) -- (1.869,-3.923) -- (1.887,-3.902) -- (1.905,-3.882) -- (1.909,-3.877) -- (1.872,-3.872) -- (1.835,-3.867) -- (1.799,-3.863) -- (1.762,-3.858) -- (1.726,-3.853) -- (1.689,-3.849) -- (1.653,-3.844) -- (1.617,-3.839) -- (1.581,-3.835) -- (1.545,-3.830) -- (1.509,-3.826) -- (1.473,-3.821) -- (1.437,-3.817) -- (1.402,-3.812) -- (1.366,-3.808) -- (1.331,-3.803) -- (1.296,-3.799) -- (1.261,-3.794) -- (1.226,-3.790) -- (1.191,-3.785) -- (1.156,-3.781) -- (1.121,-3.776) -- (1.087,-3.772) -- (1.052,-3.767) -- (1.018,-3.763) -- (0.984,-3.759) -- (0.949,-3.754) -- (0.915,-3.750) -- (0.881,-3.746) -- (0.873,-3.744) -- (0.849,-3.763) -- (0.826,-3.782) -- (0.802,-3.801) -- (0.777,-3.820) -- (0.752,-3.840) -- (0.727,-3.859) -- (0.702,-3.879) -- (0.676,-3.900) -- (0.650,-3.920) -- (0.624,-3.941) -- (0.597,-3.962) -- (0.570,-3.983) -- (0.543,-4.005) -- (0.515,-4.027) -- (0.487,-4.049) -- (0.458,-4.072) -- (0.429,-4.095) -- (0.400,-4.118) -- (0.370,-4.141) -- (0.340,-4.165) -- (0.309,-4.189) -- (0.278,-4.214) -- (0.247,-4.239) -- (0.215,-4.264) -- (0.182,-4.290) -- (0.149,-4.316) -- (0.116,-4.342) -- (0.082,-4.369) -- (0.047,-4.396) -- (0.039,-4.403) -- (0.078,-4.409) -- (0.117,-4.415) -- (0.156,-4.422) -- (0.195,-4.428) -- (0.235,-4.435) -- (0.275,-4.441) -- (0.315,-4.447) -- (0.355,-4.454) -- (0.395,-4.460) -- (0.435,-4.467) -- (0.475,-4.473) -- (0.516,-4.480) -- (0.557,-4.487) -- (0.598,-4.493) -- (0.639,-4.500) -- (0.680,-4.507) -- (0.721,-4.513) -- (0.762,-4.520) -- (0.804,-4.527) -- (0.846,-4.533) -- (0.888,-4.540) -- (0.930,-4.547) -- (0.972,-4.554) -- (1.014,-4.561) -- (1.057,-4.568) -- (1.099,-4.574) -- (1.142,-4.581) -- (1.185,-4.588) -- (1.228,-4.595) -- (1.272,-4.602);
\draw[draw={rgb,255:red,47;green,79;blue,179},line width=1.4pt,line cap=round] (1.272,-4.602) -- (1.298,-4.572);
\draw[draw={rgb,255:red,49;green,78;blue,178},line width=1.4pt,line cap=round] (1.298,-4.572) -- (1.325,-4.542);
\draw[draw={rgb,255:red,51;green,78;blue,177},line width=1.4pt,line cap=round] (1.325,-4.542) -- (1.350,-4.513);
\draw[draw={rgb,255:red,53;green,77;blue,176},line width=1.4pt,line cap=round] (1.350,-4.513) -- (1.376,-4.484);
\draw[draw={rgb,255:red,55;green,76;blue,175},line width=1.4pt,line cap=round] (1.376,-4.484) -- (1.401,-4.455);
\draw[draw={rgb,255:red,57;green,76;blue,174},line width=1.4pt,line cap=round] (1.401,-4.455) -- (1.426,-4.427);
\draw[draw={rgb,255:red,59;green,75;blue,173},line width=1.4pt,line cap=round] (1.426,-4.427) -- (1.450,-4.399);
\draw[draw={rgb,255:red,61;green,74;blue,172},line width=1.4pt,line cap=round] (1.450,-4.399) -- (1.474,-4.372);
\draw[draw={rgb,255:red,63;green,74;blue,171},line width=1.4pt,line cap=round] (1.474,-4.372) -- (1.497,-4.345);
\draw[draw={rgb,255:red,65;green,73;blue,170},line width=1.4pt,line cap=round] (1.497,-4.345) -- (1.521,-4.319);
\draw[draw={rgb,255:red,68;green,73;blue,169},line width=1.4pt,line cap=round] (1.521,-4.319) -- (1.544,-4.293);
\draw[draw={rgb,255:red,70;green,72;blue,168},line width=1.4pt,line cap=round] (1.544,-4.293) -- (1.566,-4.267);
\draw[draw={rgb,255:red,72;green,71;blue,167},line width=1.4pt,line cap=round] (1.566,-4.267) -- (1.588,-4.242);
\draw[draw={rgb,255:red,74;green,71;blue,166},line width=1.4pt,line cap=round] (1.588,-4.242) -- (1.610,-4.217);
\draw[draw={rgb,255:red,76;green,70;blue,165},line width=1.4pt,line cap=round] (1.610,-4.217) -- (1.632,-4.192);
\draw[draw={rgb,255:red,78;green,69;blue,164},line width=1.4pt,line cap=round] (1.632,-4.192) -- (1.653,-4.168);
\draw[draw={rgb,255:red,80;green,69;blue,163},line width=1.4pt,line cap=round] (1.653,-4.168) -- (1.674,-4.144);
\draw[draw={rgb,255:red,82;green,68;blue,162},line width=1.4pt,line cap=round] (1.674,-4.144) -- (1.695,-4.121);
\draw[draw={rgb,255:red,84;green,67;blue,161},line width=1.4pt,line cap=round] (1.695,-4.121) -- (1.715,-4.098);
\draw[draw={rgb,255:red,86;green,67;blue,160},line width=1.4pt,line cap=round] (1.715,-4.098) -- (1.735,-4.075);
\draw[draw={rgb,255:red,88;green,66;blue,159},line width=1.4pt,line cap=round] (1.735,-4.075) -- (1.755,-4.052);
\draw[draw={rgb,255:red,90;green,65;blue,158},line width=1.4pt,line cap=round] (1.755,-4.052) -- (1.775,-4.030);
\draw[draw={rgb,255:red,92;green,65;blue,157},line width=1.4pt,line cap=round] (1.775,-4.030) -- (1.794,-4.008);
\draw[draw={rgb,255:red,94;green,64;blue,156},line width=1.4pt,line cap=round] (1.794,-4.008) -- (1.813,-3.986);
\draw[draw={rgb,255:red,96;green,63;blue,155},line width=1.4pt,line cap=round] (1.813,-3.986) -- (1.832,-3.965);
\draw[draw={rgb,255:red,98;green,63;blue,154},line width=1.4pt,line cap=round] (1.832,-3.965) -- (1.851,-3.944);
\draw[draw={rgb,255:red,100;green,62;blue,153},line width=1.4pt,line cap=round] (1.851,-3.944) -- (1.869,-3.923);
\draw[draw={rgb,255:red,102;green,61;blue,152},line width=1.4pt,line cap=round] (1.869,-3.923) -- (1.887,-3.902);
\draw[draw={rgb,255:red,104;green,61;blue,151},line width=1.4pt,line cap=round] (1.887,-3.902) -- (1.905,-3.882);
\draw[draw={rgb,255:red,106;green,60;blue,150},line width=1.4pt,line cap=round] (1.905,-3.882) -- (1.909,-3.877);
\draw[draw={rgb,255:red,108;green,60;blue,150},line width=1.4pt,line cap=round] (1.909,-3.877) -- (1.872,-3.872);
\draw[draw={rgb,255:red,111;green,59;blue,149},line width=1.4pt,line cap=round] (1.872,-3.872) -- (1.835,-3.867);
\draw[draw={rgb,255:red,113;green,58;blue,148},line width=1.4pt,line cap=round] (1.835,-3.867) -- (1.799,-3.863);
\draw[draw={rgb,255:red,115;green,58;blue,147},line width=1.4pt,line cap=round] (1.799,-3.863) -- (1.762,-3.858);
\draw[draw={rgb,255:red,117;green,57;blue,146},line width=1.4pt,line cap=round] (1.762,-3.858) -- (1.726,-3.853);
\draw[draw={rgb,255:red,119;green,56;blue,145},line width=1.4pt,line cap=round] (1.726,-3.853) -- (1.689,-3.849);
\draw[draw={rgb,255:red,121;green,56;blue,144},line width=1.4pt,line cap=round] (1.689,-3.849) -- (1.653,-3.844);
\draw[draw={rgb,255:red,123;green,55;blue,143},line width=1.4pt,line cap=round] (1.653,-3.844) -- (1.617,-3.839);
\draw[draw={rgb,255:red,125;green,54;blue,142},line width=1.4pt,line cap=round] (1.617,-3.839) -- (1.581,-3.835);
\draw[draw={rgb,255:red,127;green,54;blue,141},line width=1.4pt,line cap=round] (1.581,-3.835) -- (1.545,-3.830);
\draw[draw={rgb,255:red,129;green,53;blue,140},line width=1.4pt,line cap=round] (1.545,-3.830) -- (1.509,-3.826);
\draw[draw={rgb,255:red,131;green,52;blue,139},line width=1.4pt,line cap=round] (1.509,-3.826) -- (1.473,-3.821);
\draw[draw={rgb,255:red,133;green,52;blue,138},line width=1.4pt,line cap=round] (1.473,-3.821) -- (1.437,-3.817);
\draw[draw={rgb,255:red,135;green,51;blue,137},line width=1.4pt,line cap=round] (1.437,-3.817) -- (1.402,-3.812);
\draw[draw={rgb,255:red,137;green,50;blue,136},line width=1.4pt,line cap=round] (1.402,-3.812) -- (1.366,-3.808);
\draw[draw={rgb,255:red,139;green,50;blue,135},line width=1.4pt,line cap=round] (1.366,-3.808) -- (1.331,-3.803);
\draw[draw={rgb,255:red,141;green,49;blue,134},line width=1.4pt,line cap=round] (1.331,-3.803) -- (1.296,-3.799);
\draw[draw={rgb,255:red,143;green,48;blue,133},line width=1.4pt,line cap=round] (1.296,-3.799) -- (1.261,-3.794);
\draw[draw={rgb,255:red,145;green,48;blue,132},line width=1.4pt,line cap=round] (1.261,-3.794) -- (1.226,-3.790);
\draw[draw={rgb,255:red,147;green,47;blue,131},line width=1.4pt,line cap=round] (1.226,-3.790) -- (1.191,-3.785);
\draw[draw={rgb,255:red,150;green,46;blue,130},line width=1.4pt,line cap=round] (1.191,-3.785) -- (1.156,-3.781);
\draw[draw={rgb,255:red,152;green,46;blue,129},line width=1.4pt,line cap=round] (1.156,-3.781) -- (1.121,-3.776);
\draw[draw={rgb,255:red,154;green,45;blue,128},line width=1.4pt,line cap=round] (1.121,-3.776) -- (1.087,-3.772);
\draw[draw={rgb,255:red,156;green,45;blue,127},line width=1.4pt,line cap=round] (1.087,-3.772) -- (1.052,-3.767);
\draw[draw={rgb,255:red,158;green,44;blue,126},line width=1.4pt,line cap=round] (1.052,-3.767) -- (1.018,-3.763);
\draw[draw={rgb,255:red,160;green,43;blue,125},line width=1.4pt,line cap=round] (1.018,-3.763) -- (0.984,-3.759);
\draw[draw={rgb,255:red,162;green,43;blue,124},line width=1.4pt,line cap=round] (0.984,-3.759) -- (0.949,-3.754);
\draw[draw={rgb,255:red,164;green,42;blue,123},line width=1.4pt,line cap=round] (0.949,-3.754) -- (0.915,-3.750);
\draw[draw={rgb,255:red,166;green,41;blue,122},line width=1.4pt,line cap=round] (0.915,-3.750) -- (0.881,-3.746);
\draw[draw={rgb,255:red,168;green,41;blue,121},line width=1.4pt,line cap=round] (0.881,-3.746) -- (0.873,-3.744);
\draw[draw={rgb,255:red,170;green,40;blue,120},line width=1.4pt,line cap=round] (0.873,-3.744) -- (0.849,-3.763);
\draw[draw={rgb,255:red,171;green,41;blue,118},line width=1.4pt,line cap=round] (0.849,-3.763) -- (0.826,-3.782);
\draw[draw={rgb,255:red,172;green,43;blue,117},line width=1.4pt,line cap=round] (0.826,-3.782) -- (0.802,-3.801);
\draw[draw={rgb,255:red,173;green,45;blue,115},line width=1.4pt,line cap=round] (0.802,-3.801) -- (0.777,-3.820);
\draw[draw={rgb,255:red,174;green,46;blue,114},line width=1.4pt,line cap=round] (0.777,-3.820) -- (0.752,-3.840);
\draw[draw={rgb,255:red,175;green,47;blue,112},line width=1.4pt,line cap=round] (0.752,-3.840) -- (0.727,-3.859);
\draw[draw={rgb,255:red,176;green,49;blue,111},line width=1.4pt,line cap=round] (0.727,-3.859) -- (0.702,-3.879);
\draw[draw={rgb,255:red,177;green,50;blue,109},line width=1.4pt,line cap=round] (0.702,-3.879) -- (0.676,-3.900);
\draw[draw={rgb,255:red,177;green,52;blue,108},line width=1.4pt,line cap=round] (0.676,-3.900) -- (0.650,-3.920);
\draw[draw={rgb,255:red,178;green,53;blue,106},line width=1.4pt,line cap=round] (0.650,-3.920) -- (0.624,-3.941);
\draw[draw={rgb,255:red,179;green,55;blue,105},line width=1.4pt,line cap=round] (0.624,-3.941) -- (0.597,-3.962);
\draw[draw={rgb,255:red,180;green,56;blue,103},line width=1.4pt,line cap=round] (0.597,-3.962) -- (0.570,-3.983);
\draw[draw={rgb,255:red,181;green,58;blue,102},line width=1.4pt,line cap=round] (0.570,-3.983) -- (0.543,-4.005);
\draw[draw={rgb,255:red,182;green,59;blue,100},line width=1.4pt,line cap=round] (0.543,-4.005) -- (0.515,-4.027);
\draw[draw={rgb,255:red,183;green,61;blue,99},line width=1.4pt,line cap=round] (0.515,-4.027) -- (0.487,-4.049);
\draw[draw={rgb,255:red,184;green,62;blue,97},line width=1.4pt,line cap=round] (0.487,-4.049) -- (0.458,-4.072);
\draw[draw={rgb,255:red,185;green,64;blue,95},line width=1.4pt,line cap=round] (0.458,-4.072) -- (0.429,-4.095);
\draw[draw={rgb,255:red,186;green,66;blue,94},line width=1.4pt,line cap=round] (0.429,-4.095) -- (0.400,-4.118);
\draw[draw={rgb,255:red,187;green,67;blue,92},line width=1.4pt,line cap=round] (0.400,-4.118) -- (0.370,-4.141);
\draw[draw={rgb,255:red,188;green,68;blue,91},line width=1.4pt,line cap=round] (0.370,-4.141) -- (0.340,-4.165);
\draw[draw={rgb,255:red,189;green,70;blue,89},line width=1.4pt,line cap=round] (0.340,-4.165) -- (0.309,-4.189);
\draw[draw={rgb,255:red,190;green,72;blue,88},line width=1.4pt,line cap=round] (0.309,-4.189) -- (0.278,-4.214);
\draw[draw={rgb,255:red,191;green,73;blue,86},line width=1.4pt,line cap=round] (0.278,-4.214) -- (0.247,-4.239);
\draw[draw={rgb,255:red,191;green,74;blue,85},line width=1.4pt,line cap=round] (0.247,-4.239) -- (0.215,-4.264);
\draw[draw={rgb,255:red,192;green,76;blue,83},line width=1.4pt,line cap=round] (0.215,-4.264) -- (0.182,-4.290);
\draw[draw={rgb,255:red,193;green,78;blue,82},line width=1.4pt,line cap=round] (0.182,-4.290) -- (0.149,-4.316);
\draw[draw={rgb,255:red,194;green,79;blue,80},line width=1.4pt,line cap=round] (0.149,-4.316) -- (0.116,-4.342);
\draw[draw={rgb,255:red,195;green,80;blue,79},line width=1.4pt,line cap=round] (0.116,-4.342) -- (0.082,-4.369);
\draw[draw={rgb,255:red,196;green,82;blue,77},line width=1.4pt,line cap=round] (0.082,-4.369) -- (0.047,-4.396);
\draw[draw={rgb,255:red,197;green,84;blue,76},line width=1.4pt,line cap=round] (0.047,-4.396) -- (0.039,-4.403);
\draw[draw={rgb,255:red,198;green,85;blue,74},line width=1.4pt,line cap=round] (0.039,-4.403) -- (0.078,-4.409);
\draw[draw={rgb,255:red,199;green,86;blue,72},line width=1.4pt,line cap=round] (0.078,-4.409) -- (0.117,-4.415);
\draw[draw={rgb,255:red,200;green,88;blue,71},line width=1.4pt,line cap=round] (0.117,-4.415) -- (0.156,-4.422);
\draw[draw={rgb,255:red,201;green,90;blue,69},line width=1.4pt,line cap=round] (0.156,-4.422) -- (0.195,-4.428);
\draw[draw={rgb,255:red,202;green,91;blue,68},line width=1.4pt,line cap=round] (0.195,-4.428) -- (0.235,-4.435);
\draw[draw={rgb,255:red,203;green,92;blue,66},line width=1.4pt,line cap=round] (0.235,-4.435) -- (0.275,-4.441);
\draw[draw={rgb,255:red,204;green,94;blue,65},line width=1.4pt,line cap=round] (0.275,-4.441) -- (0.315,-4.447);
\draw[draw={rgb,255:red,205;green,96;blue,63},line width=1.4pt,line cap=round] (0.315,-4.447) -- (0.355,-4.454);
\draw[draw={rgb,255:red,205;green,97;blue,62},line width=1.4pt,line cap=round] (0.355,-4.454) -- (0.395,-4.460);
\draw[draw={rgb,255:red,206;green,98;blue,60},line width=1.4pt,line cap=round] (0.395,-4.460) -- (0.435,-4.467);
\draw[draw={rgb,255:red,207;green,100;blue,59},line width=1.4pt,line cap=round] (0.435,-4.467) -- (0.475,-4.473);
\draw[draw={rgb,255:red,208;green,102;blue,57},line width=1.4pt,line cap=round] (0.475,-4.473) -- (0.516,-4.480);
\draw[draw={rgb,255:red,209;green,103;blue,56},line width=1.4pt,line cap=round] (0.516,-4.480) -- (0.557,-4.487);
\draw[draw={rgb,255:red,210;green,104;blue,54},line width=1.4pt,line cap=round] (0.557,-4.487) -- (0.598,-4.493);
\draw[draw={rgb,255:red,211;green,106;blue,53},line width=1.4pt,line cap=round] (0.598,-4.493) -- (0.639,-4.500);
\draw[draw={rgb,255:red,212;green,108;blue,51},line width=1.4pt,line cap=round] (0.639,-4.500) -- (0.680,-4.507);
\draw[draw={rgb,255:red,213;green,109;blue,49},line width=1.4pt,line cap=round] (0.680,-4.507) -- (0.721,-4.513);
\draw[draw={rgb,255:red,214;green,110;blue,48},line width=1.4pt,line cap=round] (0.721,-4.513) -- (0.762,-4.520);
\draw[draw={rgb,255:red,215;green,112;blue,46},line width=1.4pt,line cap=round] (0.762,-4.520) -- (0.804,-4.527);
\draw[draw={rgb,255:red,216;green,114;blue,45},line width=1.4pt,line cap=round] (0.804,-4.527) -- (0.846,-4.533);
\draw[draw={rgb,255:red,217;green,115;blue,43},line width=1.4pt,line cap=round] (0.846,-4.533) -- (0.888,-4.540);
\draw[draw={rgb,255:red,218;green,117;blue,42},line width=1.4pt,line cap=round] (0.888,-4.540) -- (0.930,-4.547);
\draw[draw={rgb,255:red,219;green,118;blue,40},line width=1.4pt,line cap=round] (0.930,-4.547) -- (0.972,-4.554);
\draw[draw={rgb,255:red,219;green,120;blue,39},line width=1.4pt,line cap=round] (0.972,-4.554) -- (1.014,-4.561);
\draw[draw={rgb,255:red,220;green,121;blue,37},line width=1.4pt,line cap=round] (1.014,-4.561) -- (1.057,-4.568);
\draw[draw={rgb,255:red,221;green,122;blue,36},line width=1.4pt,line cap=round] (1.057,-4.568) -- (1.099,-4.574);
\draw[draw={rgb,255:red,222;green,124;blue,34},line width=1.4pt,line cap=round] (1.099,-4.574) -- (1.142,-4.581);
\draw[draw={rgb,255:red,223;green,126;blue,33},line width=1.4pt,line cap=round] (1.142,-4.581) -- (1.185,-4.588);
\draw[draw={rgb,255:red,224;green,127;blue,31},line width=1.4pt,line cap=round] (1.185,-4.588) -- (1.228,-4.595);
\draw[draw={rgb,255:red,225;green,128;blue,30},line width=1.4pt,line cap=round] (1.228,-4.595) -- (1.272,-4.602);
\draw[white,line width=1.2pt,-{Stealth[length=2.7mm,width=2.5mm]}] (1.566,-4.267) -- (1.588,-4.242);
\draw[draw={rgb,255:red,74;green,71;blue,166},line width=1.2pt,-{Stealth[length=2.1mm,width=1.9mm]}] (1.566,-4.267) -- (1.588,-4.242);
\draw[white,line width=1.2pt,-{Stealth[length=2.7mm,width=2.5mm]}] (1.437,-3.817) -- (1.402,-3.812);
\draw[draw={rgb,255:red,137;green,50;blue,136},line width=1.2pt,-{Stealth[length=2.1mm,width=1.9mm]}] (1.437,-3.817) -- (1.402,-3.812);
\draw[white,line width=1.2pt,-{Stealth[length=2.7mm,width=2.5mm]}] (0.487,-4.049) -- (0.458,-4.072);
\draw[draw={rgb,255:red,185;green,64;blue,95},line width=1.2pt,-{Stealth[length=2.1mm,width=1.9mm]}] (0.487,-4.049) -- (0.458,-4.072);
\draw[white,line width=1.2pt,-{Stealth[length=2.7mm,width=2.5mm]}] (0.598,-4.493) -- (0.639,-4.500);
\draw[draw={rgb,255:red,212;green,108;blue,51},line width=1.2pt,-{Stealth[length=2.1mm,width=1.9mm]}] (0.598,-4.493) -- (0.639,-4.500);
\fill[fill={rgb,255:red,47;green,79;blue,179},draw=white,line width=0.5pt] (1.272,-4.602) circle (1.9pt);
\fill[fill={rgb,255:red,179;green,55;blue,105},fill opacity=0.18] (1.729,-3.210) -- (0.701,-3.106) -- (0.779,-3.688) -- (1.777,-3.814) -- cycle;
\draw[draw={rgb,255:red,179;green,55;blue,105},line width=0.6pt,line join=round] (1.729,-3.210) -- (0.701,-3.106) -- (0.779,-3.688) -- (1.777,-3.814) -- cycle;
\draw[draw={rgb,255:red,179;green,55;blue,105},line width=0.45pt] (0.624,-3.941) -- (1.729,-3.210);
\draw[draw={rgb,255:red,179;green,55;blue,105},line width=0.45pt] (0.624,-3.941) -- (0.701,-3.106);
\draw[draw={rgb,255:red,179;green,55;blue,105},line width=0.45pt] (0.624,-3.941) -- (0.779,-3.688);
\draw[draw={rgb,255:red,179;green,55;blue,105},line width=0.45pt] (0.624,-3.941) -- (1.777,-3.814);
\fill[fill={rgb,255:red,179;green,55;blue,105},draw=white,line width=0.4pt] (0.624,-3.941) circle (1.5pt);
\node[lbl,anchor=south west,align=left] at (0,0.02) {\textbf{3D memory grown from one image}};
\node[lbl,anchor=south east,align=right] at (6.050,-0.420) {\textbf{splatted to the camera} (frame 280)};
\node[img,anchor=north west] (T0) at (2.970,-0.440) {\includegraphics[width=1.500cm]{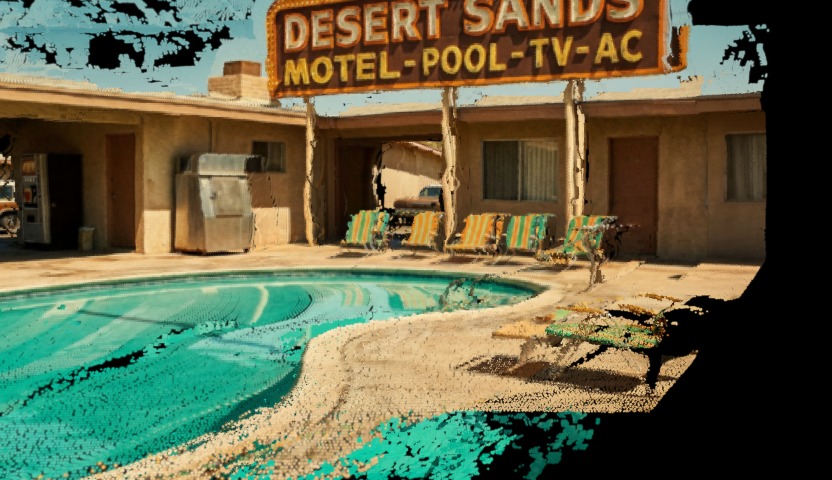}};
\draw[draw={rgb,255:red,179;green,55;blue,105},line width=0.7pt] (T0.south west) rectangle (T0.north east);
\node[font=\tiny,text=white,fill=black!65,inner sep=1pt,anchor=south west] at (T0.south west) {RGB};
\node[img,anchor=north west] (T1) at (4.550,-0.440) {\includegraphics[width=1.500cm]{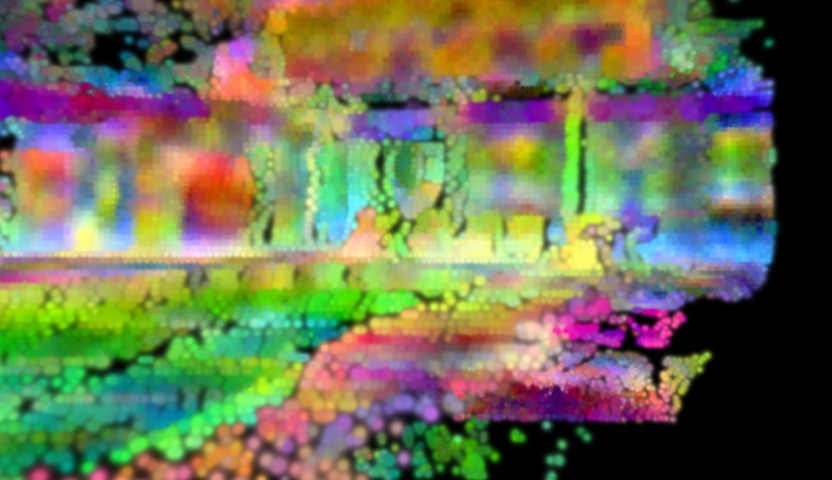}};
\draw[draw={rgb,255:red,179;green,55;blue,105},line width=0.7pt] (T1.south west) rectangle (T1.north east);
\node[font=\tiny,text=white,fill=black!65,inner sep=1pt,anchor=south west] at (T1.south west) {features};
\draw[draw={rgb,255:red,179;green,55;blue,105},line width=0.5pt,densely dotted] (1.246,-3.455) -- (4.510,-1.306);
\node[img,anchor=south east] (I) at (6.08,-5.495) {\includegraphics[width=1.75cm]{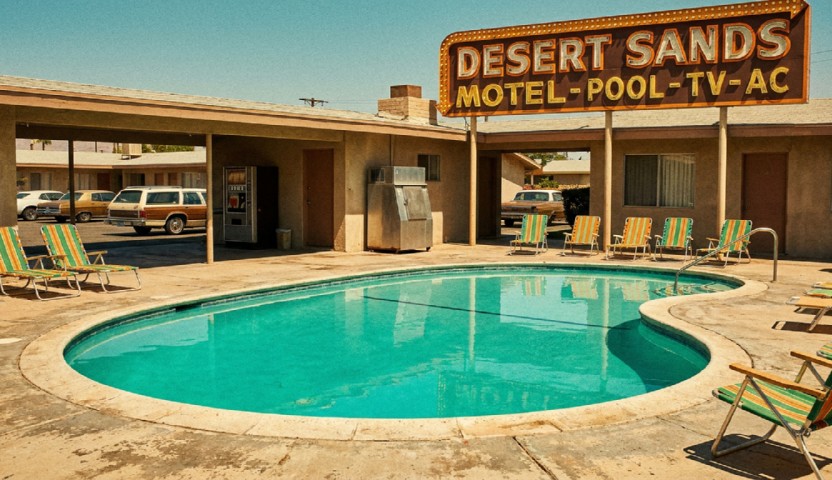}};
\draw[draw={rgb,255:red,47;green,79;blue,179},line width=0.9pt] (I.south west) rectangle (I.north east);
\node[lbl,anchor=south east] at (I.north east) {\textbf{input}};
\node[img,anchor=south west] at (0.02,-5.175) {\includegraphics[width=0.34cm,height=0.2cm]{fig/teaser/r0091_input.jpg}};
\node[lbl,anchor=west] at (0.38,-5.075) {from the input image};
\fill[fill={rgb,255:red,92;green,100;blue,205}] (0.02,-5.455) rectangle (0.36,-5.255);
\node[lbl,anchor=west] at (0.38,-5.355) {generated, written back (58\%)};
\end{tikzpicture}}
\vspace{-0.6em}
\captionof{figure}{\textbf{Revisiting a generated world.}
From one image and a camera path, \method generates long videos and records what it generates in a geometry-aware 3D memory.
Left: the memory before the loop closes, drawn as Gaussians; generated keyframes written back (blue-violet) make up 58\% of its points. At each frame the memory is splatted into the camera as RGB (black: not yet covered) and as geometric features, which condition the generator.
Right: more scenes with input and camera path; the top bar of each frame marks its place on the path, and every path returns to its start, where the scene of the input is reproduced.
Examples from R2M-Bench~\cite{r2mbench}, WorldMemBench~\cite{worldmembench} and \bench. (Best viewed in color)}
\label{fig:teaser}
\vspace{0.4em}
\end{center}
}]

%% file: sec/0_abstract.tex
\begin{abstract}
The promise of a world model is that anything it generates becomes part of a growing world that stays consistent when revisited.
Existing video world models can recall what they observed, yet often fail to recover what they generated themselves, reinventing the scene when the camera returns.
We present \method, a video world model that makes its own generations part of a persistent 3D memory.
\method maintains a growing 3D representation of everything it has observed or generated.
Its points carry RGB appearance and features from a geometry foundation model, both splatted into each target view to condition generation.
Generated keyframes are written at the commanded camera poses into regions the memory does not yet cover, so the memory grows without overwriting observed content.
On RealEstate10K, \method outperforms four of five baselines in image fidelity on every protocol they run, and it ranks first among video models on R2M-Bench and second on WorldMemBench.
Existing benchmarks score revisits of generated regions without ground truth, or returns to ground truth over short loops.
We therefore introduce \bench, which does both on one long path: the camera explores unseen regions, revisits the content it generated there, and returns to its starting view.
On \bench, \method revisits generated content with 32\% lower error than the closest prior 3D-memory model and returns home 5.1\dB closer to the ground truth.
\end{abstract}

%% file: sec/1_intro.tex
\section{Introduction}
\label{sec:intro}

A world model is built to be explored: a user steers the camera, and the model generates what the camera sees.
The promise is that whatever it generates becomes part of a growing world, so a place would look the same when the camera returns to it.
A video generator can keep this promise over a short range through attention, but its context is volatile, so previously generated contents are lost over long paths, drifting the world at revisits.

Recent world models therefore pair the generator with an explicit 3D memory~\cite{gen3c,voyager,spatia,lsmworld,worldwarp}: past frames are lifted into 3D and rendered at each commanded camera, providing a persistent geometric reference for generation.
Such a memory usually serves what the model observed better than what it generated.
GEN3C keeps the source frame and only the latest generated frame~\cite{gen3c}, so earlier generations are no longer in its memory when the camera returns.
Spatia rebuilds its whole cache from the generated frames at every update~\cite{spatia}, yet the stored geometry of a region can change between two visits, and on long paths that return through generated regions it may again reinvent the scene (\cref{sec:journey-results}).

We present \method (\cref{fig:teaser}), a video world model built around a geometry-aware 3D memory that it both reads and writes, so that generated regions are reproduced, not reinvented, on a revisit.
Reproducing a generated region requires two things: the memory must store a region in a form that remains usable when the region is seen from another view, and it must record generated regions, not only observed ones. In Ithaca, generated keyframes are written at the commanded camera poses, so generated regions are never forgotten. The generator is trained to generate from projected versions of this 3D memory into 2D.

Many 3D memories store color alone~\cite{gen3c,voyager,worldwarp,flexworld,spatia} which is an inefficient representation as colors can have high-frequency changes in areas of high texture. It is also affected by lighting, hence could inherently be different based on camera positions. On the other hand, intrinsic properties of a 3D point can be represented by view-independent feature vectors~\cite{longlrmpp}, which can be projected into the 2D space via Gaussian splatting to feed into the generator.
Following this idea, a novel contribution of the paper is that the 3D points of our memory carry RGB appearance together with features from a geometry foundation model~\cite{vggtomega}, and both are splatted into the target view to condition the generator.

Few benchmarks test a long path that revisits generated content and returns to ground truth: %
most RealEstate10K~\cite{re10k} test trajectories (96\%) move in one direction, no WorldScore~\cite{worldscore} path returns to its start, the loops that do return are short, and recent memory benchmarks~\cite{r2mbench,worldmembench,worldtrace,worldkv} have no ground-truth trajectory to come home to.
We therefore introduce \bench (\cref{fig:journey}), in which the camera follows a real trajectory, leaves it to explore unseen space, revisits what the model generated there, and returns along the real path to its starting view.
On \bench, the proposed memory design halves the revisit error of the same model without write-back, which short out-and-back loops miss~(\cref{sec:ablations}).

\noindent\textbf{Contributions.}
\begin{itemize}[leftmargin=*,itemsep=1pt,topsep=2pt]
\item We propose to use a 3D memory that stores the position, color and a feature vector for each 3D Gaussian %
(\cref{sec:memory,sec:writer}).
\item A video generator is trained to follow the splatting result of this memory, %
with a novel segment hand-off that removes the jump at segment boundaries (\cref{sec:training,sec:handoff}).
\item \bench, a long-horizon benchmark of 585 frames in eight segments that tests video consistency with a camera path that returns to the initial location %
(\cref{sec:benchmark}).
\item Ithaca outperforms all similar-sized models on RealEstate10K and R2M-Bench, and is at second place on WorldMemBench. On \bench, \method outperforms Spatia by 5.1\dB in PSNR and GEN3C by a significant $12\%$ in LPIPS, %
while generating about $1.8{\times}$ faster.
\end{itemize}

%% file: sec/2_related.tex
\section{Related Work}
\label{sec:related}

\noindent\textbf{Camera control and memory.}
Camera-controlled generators inject camera path as ray embeddings~\cite{motionctrl,cameractrl,ac3d} or as renderings of a reconstruction~\cite{viewcrafter,trajectorycrafter,uni3c,gen3c}, match source-video tokens by attention~\cite{recammaster}, or synthesize novel views directly~\cite{seva}.
A camera signal carries no record of what has been generated, so recent world models add a memory.
One family retrieves past frames or patches by geometry and places them in the generator's context~\cite{worldmem,vmem,contextasmemory,anchorweave,mosaicmem,lyra2,memoryforcing,worldkv}.
A second family renders an explicit 3D memory at the target camera, which ties every view to one geometry.
Most such memories store RGB or RGB-D points~\cite{gen3c,voyager,worldwarp,flexworld}, or a point cloud with retrieved reference frames~\cite{spatia}.
Others place VAE latents or features on points, Gaussians or voxels~\cite{lsmworld,robustdreamer,mvsplat360,geonvs,splatent,persistent3d}. The closest to ours, E$^3$C, pairs RGB with VAE-latent descriptors on one point cloud~\cite{e3c}.
Spatia and LSM-World build on the same base video generation model as our \method, and store RGB and VAE latents as memory, respectively.
\method renders a 3D memory and, similar to  Spatia, also retrieves reference frames, so it belongs to both families. Ithaca differs in that its 3D points carry RGB together with features of a geometry foundation model~\cite{dust3r,vggt,vggtomega,mapanything}.

\noindent\textbf{Growing the memory over long horizons.}
A memory that holds only the input cannot tie two visits of a generated region, so generated content has to enter it.
Iterative scene generation renders an explicit scene at the next camera and inpaints only its holes~\cite{text2room,scenescape,wonderjourney,wonderworld}.
Video world models admit generated content in different ways.
Spatia rebuilds the whole memory from all generated frames~\cite{spatia}, which re-estimates points that are already stored.
GEN3C keeps only the source and the latest generated frame~\cite{gen3c}, which leaves earlier generations out.
Lyra~2.0 keeps per-frame geometry without fusing it into a global representation~\cite{lyra2}, Robust Dreamer merges generated latents into Gaussians with predicted confidences~\cite{robustdreamer}, and Voyager lifts every generated frame with the depth its video model generates and adds the points its cache does not show~\cite{voyager}.
Instead, our proposed \method incrementally writes 3D Gaussians  generated from a geometry foundation model with world coordinates, %
and the memory is never rebuilt.%

\noindent\textbf{Evaluating memory-based world models.}
Camera-controlled and 3D-memory models are scored on novel views along ground-truth paths~\cite{gen3c,voyager,spatia,vmem}, on WorldScore~\cite{worldscore} and on short out-and-back loops~\cite{spatia,lsmworld,worldplay,vmem}.
Recent memory benchmarks~\cite{r2mbench,worldmembench,worldtrace,worldkv} compare a revisit with the model's own first visit, so there is no ground truth to return to.
\bench starts and ends on a real trajectory with ground truth and detours into unseen space in between, so it scores both the return and the revisit of generated content.

%% file: sec/3_method.tex
\section{Method}
\label{sec:method}

\input{fig/overview}

\noindent\textbf{Overview.}
Given one or a few source images, a caption and a commanded camera path $\{C_1, \ldots, C_t\}$, \method generates a video whose frame $t$ is seen from $C_t$.
It builds on \wan~\cite{wan}, a diffusion transformer trained with flow matching~\cite{flowmatching} on the latents of a video VAE. %
\method keeps a persistent 3D memory $\Mem$ and runs one pass per video segment (\cref{fig:overview}): it \emph{reads} the memory by rendering it at the cameras of the segment and retrieving its most relevant keyframes, \emph{generates} the segment conditioned on both, and \emph{writes} keyframes of the result back.

\subsection{A geometry-aware 3D memory}
\label{sec:memory}

The memory $\Mem$ holds \emph{keyframes} and the points lifted from them, in the world frame of the first source camera.
The keyframes are the source images, which are \emph{real}, and every eighth frame and the last frame of each generated segment, which are \emph{generated}.
Every keyframe is lifted into points which carry a color $\bc_k$ and features %
$\bff_k\in\mathbb{R}^{32}$.
Each point also records whether it is real or generated and the keyframe it came from.
Since every surface thus carries, next to its color, a descriptor from a geometry model placed in 3D on the surface itself, we call the memory \emph{geometry-aware}. %

\noindent\textbf{Lifting.}
A frozen \vggto~\cite{vggtomega} takes only images and predicts, per keyframe, a depth map $d$, a camera and one token per $16{\times}16$ pixels.
A pixel $\bp$ is lifted to $\bx=R\,d(\bp)K^{-1}\tilde{\bp}+\mathbf{t}$ with camera $(R,\mathbf{t})$ and intrinsics $K$.
Source images use the predicted camera, which fixes the world frame and $K$.
Generated keyframes use the commanded camera and $K$~\cite{spatia}, with $d$ scaled by the median depth ratio of the memory points they see (skipped if the ratios disagree).
Colors are lifted per pixel; features per $4{\times}4$-pixel cell at its mean depth, by a learned linear map that \emph{unfolds} each token into the 32-d features of its 16 cells.

\subsection{Reading the memory and generating a segment}
\label{sec:splat}

A long video is generated in segments of 81 frames.
The first segment starts from one of the source images and generates the next 80 frames, and each later segment starts from the last 9 frames of the previous one, its \emph{known frames}, and generates 72 \emph{new frames} at the next 72 commanded cameras. 
The frame at which a segment's new frames begin is a \emph{segment boundary}, where two segments meet in the output video. Additional input images are used for  VGGT-$\Omega$ and the keyframe retrieval process described next.
Before a segment is generated, \method reads the memory in two ways: it renders the points at the cameras of the segment, and it retrieves the keyframes from which those points came.

\noindent\textbf{Rendering.}
Points are splatted at each camera $C_t$ of the segment as normal-aligned Gaussian discs~\cite{gs3d,gsplat}.
With the points sorted front to back and $\alpha_k(\bp)$ the opacity of point $k$,
point $k$ enters with the standard alpha-compositing weight~\cite{gs3d}
\begin{equation*}
w_k(\bp)=\alpha_k(\bp)\prod_{j<k}\big(1-\alpha_j(\bp)\big).
\end{equation*}
The \emph{RGB rendering} $I_t$ composites the colors of the points near the front surface at each pixel.
The \emph{feature rendering} $F_t$ and the \emph{coverage} $A_t$ are
\begin{equation}
F_t(\bp)=\frac{\sum_k w_k(\bp)\,\bff_k}{\sum_k w_k(\bp)+\epsilon},
\qquad
A_t(\bp)=\sum_k w_k(\bp).
\label{eq:read}
\end{equation}
Both renderings are normalized by the accumulated opacity $A_t$, as $F_t$ is in \cref{eq:read}, so they show the surface itself, and the coverage enters the model as its own separate channel.
Gaussian splatting fills the gaps between neighboring points, so $A_t$ is low only where no point projects at all, mostly in regions the memory has not seen yet.%

\noindent\textbf{Retrieving reference keyframes.}
Because every point records the keyframe it comes from, the same splatting is used to measure how much each keyframe contributes to the segment's views.
\method sums the compositing weights per keyframe and takes the $K$ keyframes with the largest sum ($K{=}6$). %
Since a keyframe adds points only where the memory had a hole or, at a segment hand-off, where it replaces generated points (\cref{sec:writer}), its points mark the region it generated, so a camera that returns to a region retrieves the keyframes that generated it.
A retrieved keyframe is the original frame, so it shows the stored content sharply and completely, as it was first observed or generated. Hence, we use the VAE latent of the keyframes to additionally condition the generation.

\noindent\textbf{Generating the video segment.}
The generator denoises one latent sequence in which the new frames start from noise. The $K$ reference keyframes and the known frames are given as conditioning. 
For a known or new frame, the conditioning stacks five inputs at the frame's camera: the RGB rendering encoded by the frozen VAE and two additional convolutions; the feature splatting result average-pooled to the latent grid; the coverage; Plücker rays~\cite{cameractrl}; and a magnification channel that marks memory seen much closer than it was observed.
For a reference keyframe, the conditioning consists of the keyframe's own VAE latent, the feature rendering at its own camera and the Plücker rays of its pose.
The feature rendering tells the generator where each  surface from the keyframe lands in a new frame. %
The conditioning from all frames together forms $\mathbf{y}$, which enters \wan through a zero-initialized 3D convolution $\phi$ added to the patch embedding of the noisy latents $\mathbf{z}_\sigma$, $\bh=\mathrm{PatchEmbed}(\mathbf{z}_\sigma)+\phi(\mathbf{y})$. \method is fine-tuned with LoRA to accept this additional conditioning (\cref{sec:training}).%

\subsection{Writing generated content back}
\label{sec:writer}

After a segment is generated, its keyframes are lifted as in \cref{sec:memory}, marked as generated and written into the memory for both rendering and retrieval purposes. A keyframe only appends memory in the areas that are not yet covered by the previous memory, computed based on the rendering from the camera pose of the keyframe. 
With $A^{\Mem}_j$ the coverage (\cref{eq:read}) of the current memory rendered at the camera of keyframe $j$ and $\pi_j$ the projection into that camera, a new point $\bx$ is written if and only if
\begin{equation}
A^{\Mem}_j\big(\pi_j(\bx)\big)<\tfrac{1}{2}.
\label{eq:holes}
\end{equation}
Points on depth edges are also left out~\cite{mapanything}.
Points already in the memory are never re-estimated, so content invented in one segment is still found when the camera returns many segments later.
The one exception is the hand-off of \cref{sec:handoff}, which replaces generated points where two segments meet.

\subsection{Training the generator to follow the memory}
\label{sec:training}

Due to the limited compute we have, \method trains only $\phi$, the unfold map, the two convolutions and LoRA~\cite{lora} on the attention and feed-forward projections, and keeps the base model and \vggto frozen.
The objective is the flow-matching loss of the base model on the new frames of 81-frame windows from 42{,}684 RealEstate10K clips~\cite{re10k}, with the official camera poses.
We utilize several kinds of memory samples to make the training memory resemble the memory of a long rollout:
\begin{enumerate}
\item From the start of the window, for 25\% of the samples;
\item From anywhere in the clip for 45\% of the samples;
\item From the second half of the window or later, for 10\% of the samples;%
\item \emph{Generated history}: for the remaining 20\%, the known frames and the memory come from the model's own earlier generations, taken from a bank of 600 rollouts~\cite{robustdreamer}, while the new frames stay real, so the model learns from the memory it builds at runtime.
\end{enumerate}

We perform training in two stages: the first 5k steps utilize only the memory at the start of the window, followed by 2k steps that add the reference keyframes, the magnification channel and the other kinds of memory samples.
\subsection{Segment hand-off}
\label{sec:handoff}
A video longer than one segment needs a hand-off between segments that leaves no visible jump at the boundary, and \method uses two strategies for it (ablated in \cref{sec:ablations}):

\noindent\textbf{Hand-off refresh.}
For the keyframes that fall inside the next segment's known frames, \method first deletes the generated points of the memory that are visible from the keyframe's camera (on or in front of the surface it shows) and then writes all of the keyframe's points, so the memory matches the known frames the next segment starts from.
Real points are never removed.

\noindent\textbf{Soft overlap.}
Of the known frames, only the first stays clean.
The other eight are re-noised to the noise level at a quarter of sampling steps, and denoised together with the new frames from that place under the same memory conditioning, so the known and new frames are generated together.

%% file: fig/overview.tex
\begin{figure*}[t]
\centering
\includegraphics[width=\textwidth]{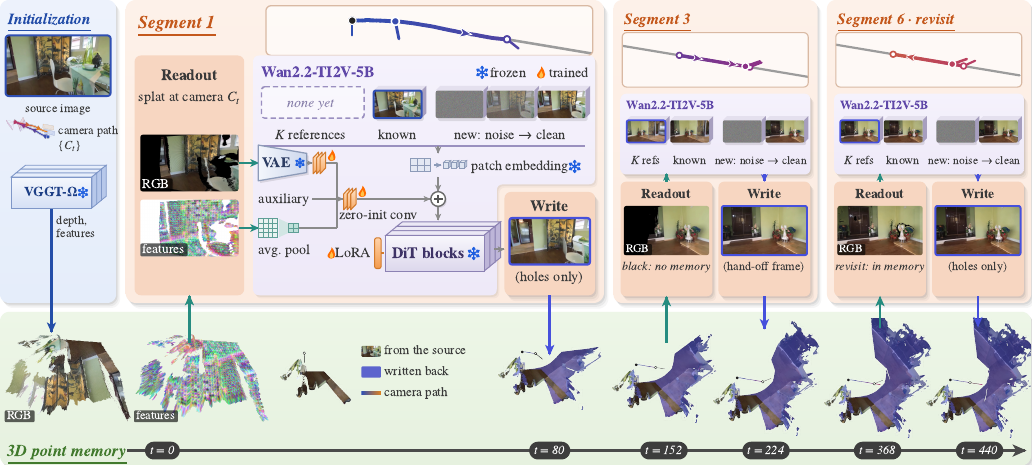}
\caption{\textbf{Overview of \method}. %
A frozen \vggto lifts the source image into 3D points with RGB and a feature vector. %
For each video segment, Ithaca reads the memory by splatting it at the commanded cameras $C_t$ and retrieving $K$ reference keyframes, from which it generates the video segment (segment 1 in detail; \cref{sec:splat}). Its keyframes are then written back at the commanded camera poses into regions the memory does not yet cover.
Segments 3 and 6: a cabinet invented where the memory is empty (black) is written back by a hand-off keyframe (\cref{sec:handoff}), retrieved as a reference and reproduced at the same pose.
Top: commanded camera paths from above (arrowheads: direction of travel); bottom: the memory before and after each shown segment. (Best viewed in color)} %
\label{fig:overview}
\end{figure*}

%% file: sec/4_benchmark.tex
\section{\bench: a long-horizon revisit test}
\label{sec:benchmark}

\input{fig/journey}

To test whether a model remembers what it generated, a camera path has to leave the observed region, so that the model must invent content, come back through that content, and end on a stretch with ground truth, so that the return is scored against real frames.
Common test paths miss at least one of the three (\cref{sec:intro}): even the two-segment loops of \cref{sec:setup}, which return, have one boundary and turn as much as $28^\circ$ from the first view (median).
\bench (\cref{fig:journey}) does all three together.

\noindent\textbf{Paths.}
A \bench path starts from one source frame of a RealEstate10K test clip and has four legs (\cref{fig:journey}a).
\emph{Out}: the camera follows the clip's real trajectory for 81 frames.
\emph{Detour}: it turns away into unseen space for $D$ segments of 72 frames, each of which yaws $30^\circ$ and moves forward by at most 0.15 of the scene depth.
\emph{Retrace}: it comes back along its own detour, so every retrace frame revisits, at the same pose, a frame the model generated at least one segment earlier.
\emph{Home}: it follows the real trajectory backwards to frame 8, where every pose has a ground-truth frame.
With $D{=}3$ a path has 585 frames in eight segments, hence seven boundaries.
Over 16 pilot paths, the median path turns $122^\circ$ from its first view over 2.8 scene depths, more than four times the rotation and twice the length of the two-segment loops.
Every method receives the same source frame, caption and per-frame cameras (RealEstate10K scale).

\noindent\textbf{Scores.}
\emph{Home fidelity}: PSNR and LPIPS~\cite{lpips} of the home leg against the ground-truth frames at the same poses, which exposes the error accumulated over the path.
\emph{Revisit error}: LPIPS between each retraced frame and the model's own outbound frame at the same pose, since invented content, despite having no ground truth,  should look the same when seen again.
\emph{Boundary stability}: a long video is generated in segments, and a poor hand-off shows as a jump where two segments meet.
For a boundary at frame $b$, the \emph{jump ratio} $J_b$ is $\mathrm{LPIPS}(f_{b-1},f_{b+1})$ over the median of the same quantity at frames inside the segments of the same video, so $J_b{=}1$ means no jump.
We report its mean and the share of boundaries above $2{\times}$.

\noindent\textbf{Safeguards.}
Revisit error and boundary stability reward a camera that does not move and a video that does not change.
\bench therefore also reports how much of the commanded detour rotation the generated video follows, and its rotation error at the end of the detour, both estimated by \vggto.
Because PSNR rewards blurry generations where content is unknown, we also measure the \emph{sharpness} (Laplacian variance) of regions the source never showed.

\noindent\textbf{Test split.}
Results are reported on 27 test paths, whose list and scorer were frozen before any method ran and which share no source video with any development or tuning set.

%% file: fig/journey.tex
\begin{figure*}[t]
\centering
\includegraphics[width=\textwidth]{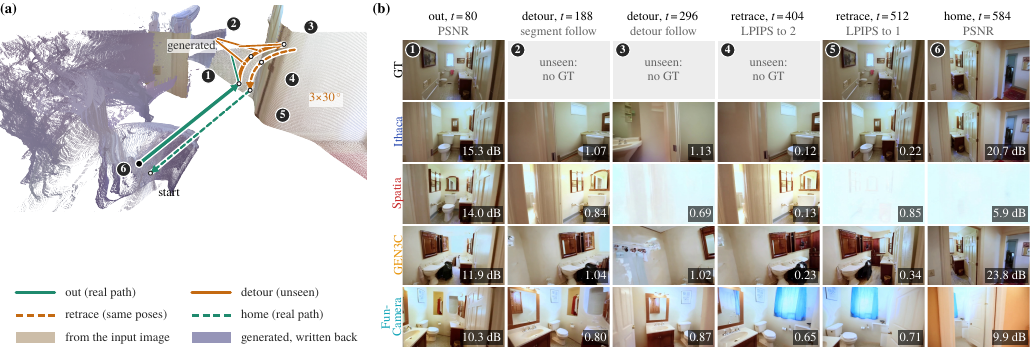}
\caption{\textbf{The \bench test.} (a) One test path ($D{=}3$, 585 frames), drawn over \method's memory of it (tinted: generated): out along the real trajectory (green), three $30^\circ$ turns into unseen space (orange), back along the detour (dashed) and home (green). (b) Frames of the four methods at the numbered stops (stops 4 and 5 are at the poses of stops 2 and 1).}
\label{fig:journey}
\end{figure*}

%% file: sec/5_experiments.tex
\section{Experiments}
\label{sec:experiments}

\input{tab/journey}
\input{fig/journey_time}
We present the main results here. Further details and additional results can be found in the supplementary material.

\subsection{Setup}
\label{sec:setup}
\input{tab/main}

\noindent\textbf{Protocols and metrics.}
We evaluate three kinds of paths on RealEstate10K~\cite{re10k} test clips, and two public memory benchmarks.
\emph{Novel views}: \emph{RE10K-nvs100} scores frames 1--120 of 100 random clips generated from the first frame, and \emph{RE10K-gap} generates one 81-frame segment from one source frame for the 100 clips with the largest camera motion.
\emph{Short returns}: \emph{revisit50} goes 81 frames out along the real trajectory and 72 frames back along the same path, so every return frame has a true frame at the same pose, and \emph{RE10K-loop} extends the return to frame 0.
\emph{Long returns} through generated content: our \bench (\cref{sec:benchmark}), on its 27 test paths.
R2M-Bench~\cite{r2mbench} and WorldMemBench~\cite{worldmembench} are run with their own scenes, paths and scorers (\cref{sec:membench}).
We report full-frame PSNR, SSIM and LPIPS~\cite{ssim,lpips}; on return paths also loop closure (\psnrc, \lpipsc) against the input frame~\cite{spatia}; \emph{self-LPIPS}, the LPIPS between a return frame and the model's own outbound frame at the same pose, on pixels that no real frame shows; \emph{MemGain}~\cite{r2mbench}, the LPIPS to an outbound frame of similar time gap that shows other content minus the LPIPS to the outbound frame at the same pose; and COLMAP~\cite{colmap} camera error.

\noindent\textbf{Baselines.}
\funcam~\cite{wanfun} shares our backbone and camera path but has no memory.
Spatia~\cite{spatia}, the closest 3D-memory model, ViewCrafter~\cite{viewcrafter}, FlexWorld~\cite{flexworld} and GEN3C~\cite{gen3c} (7B) are run from their released code and weights with their official settings.
All outputs are center-cropped to a 26:15 ratio and resized to $832{\times}480$. %
Comparisons are paired per clip or path: ``$n$ of $N$'' counts those on which \method is better, and $p$-values come from a two-sided sign test.
VMem~\cite{vmem} and SEVA~\cite{seva} generate square views and are compared separately on a center crop.
On R2M-Bench and WorldMemBench, we use the published numbers of the models they report.

\noindent\textbf{Implementation.}
The final model is trained in 2 stages (\cref{sec:training}) and run with 40 Euler steps, text guidance $g{=}5$, $K{=}6$ reference frames and write-back every 8 frames; on R2M-Bench and WorldMemBench we also report $g{=}3$ and $g{=}2$ with $K{=}4$.
All settings were chosen on development splits before the test runs.

\subsection{Results on \bench}
\label{sec:journey-results}
\input{tab/membenchmarks}

\Cref{tab:journey} reports the results on the 27 test paths.
\funcam, which has no memory, is last on revisits and at home (0.535 and 9.79\dB).

\noindent\textbf{Against the closest 3D-memory model.}
\method revisits generated content with 32\% lower error than Spatia (0.204 \vs 0.301) and returns home 5.1\dB closer to the ground truth (16.65 \vs 11.59\dB).
Spatia is behind on every column, and its boundaries jump by $2.21{\times}$ against $1.05{\times}$.

\noindent\textbf{Against a larger model.}
\method matches the 7B GEN3C in home PSNR (16.65 \vs 16.56\dB over three seeds each) and is perceptually closer to the ground truth: its home LPIPS is 0.279 against 0.318 (p=0.019 on 3-seed means). %
The only small gap is on camera control precision, where GEN3C follows the commanded rotation slightly better than ours. 

\noindent\textbf{Qualitative comparison.}
In \cref{fig:journey}b, \method shows at stop 4 the frame it generated at stop 2 and returns to the ground-truth view at stop 6.
\funcam shows different content at each return, Spatia's frames brighten until the scene is washed out, and GEN3C also returns home but blurs the regions it generates (stop 3): the sharpness of its new regions is 102 against 309 for \method, with real frames near 300.
Over all test paths (\cref{fig:journey-time}), the revisit error of \method stays low along the retrace, while Spatia's frames jump at the segment boundaries.

\noindent\textbf{Runtime.}
A 585-frame \bench path takes \method 9.9\,min of wall-clock time at $832{\times}480$ on one RTX PRO 6000, model loading included, against 41\,min for GEN3C at $1280{\times}704$ and 39\,min for Spatia at $1248{\times}704$. Thus, Ithaca takes about a quarter of their time, and $1.8{\times}$ less than GEN3C per output pixel.
The memory footprint stays small: 98\,MB after a 585-frame path (13\,MB of it features), and the features come from the same \vggto pass that predicts the depth.

\subsection{Results on RealEstate10K}
\label{sec:main}
\input{tab/ablations}

\noindent\textbf{Against same-class baselines.}
\method is ahead of every same-class baseline (\cref{tab:main}) in PSNR and LPIPS on every protocol that baseline ran.
Its PSNR margin over Spatia grows with the distance from the source (\cref{fig:margin}, right), from $+0.85$\dB on nvs100 to $+2.4$\dB on the revisit50 return and $+4.8$\dB in loop closure (\psnrc): the memory pays off most where the path returns.

\noindent\textbf{Against a larger model.}
On paths that stay near the source, \method comes within 0.4--0.7\dB of GEN3C, a 7B model at $1280{\times}704$ against our 5B backbone at $832{\times}480$, with LPIPS within 0.015 and the same camera error ($1.17^\circ$ \vs $1.18^\circ$).
On unseen content the two models tie in LPIPS (0.332 for both, 51 of 100).
The gap closes as the path leaves the source (\cref{fig:margin}, right) and is level on the \bench home leg (16.65 \vs 16.56\dB over three seeds), where \method has the lower LPIPS (\cref{sec:journey-results}).
Where the path returns to what the model itself generated, \method matches the larger model while generating each output pixel about $1.8{\times}$ faster.

\subsection{Results on memory benchmarks}
\label{sec:membench}

\noindent\textbf{R2M-Bench.}
On the official test set (\cref{tab:membench}a), \method ranks first among eight video models at $g{=}2$ (0.770 \vs 0.719 for DreamX-World-Memo).
Spatia is not among the published models; on a 30-case subset it scores 0.607 against our 0.682 at $g{=}5$.

\noindent\textbf{WorldMemBench.}
\method is second in mean rank in every configuration, behind HY-WorldPlay (\cref{tab:wmb}b).
HY-WorldPlay has a larger backbone (8B) trained on 320K real, rendered and game videos~\cite{worldplay}, whereas \method trains 165M parameters of a 5B backbone on RealEstate10K alone.

On both benchmarks, \method shows its strongest capability on geometric criteria, first on R2M-Bench geometry in two of three configurations and on WorldMemBench object geometry in all of them, which is where an explicit 3D memory is expected to help.

\subsection{Ablations}
\label{sec:ablations}

\noindent\textbf{What the memory stores.}
\Cref{tab:payload}a compares different memory strategies, with the geometry, the injection, and the training budget fixed.
Feature splatting is the best single strategy under a view change: on views rotated ${\ge}15^\circ$ from the nearest source, it beats RGB by 0.61\dB and VAE latents by 1.31\dB.
Unfolding each token into multiple points is essential: with one point per token, the same features score 2.1\dB lower.
RGB and features are complementary, and storing both improves over RGB alone by 0.72\dB and over features alone by 0.35\dB (source-covered pixels).
Trained with RGB alone, the final model loses 1.1\dB on the revisit50 return (46 of 50 clips, $p{=}4{\times}10^{-10}$) and is behind the full model on \bench in every sampling seed (\cref{tab:payload}a, bottom).

\noindent\textbf{How the memory is read.}
\Cref{tab:pipeline}b changes one inference component at a time. Without the reference frames, the revisit50 return loses 1.9\dB and loop closure 6.9\dB, because a retrieved keyframe shows sharp and complete what the rendering stretches or misses.

\noindent\textbf{How the memory grows.}
Memory write-back is essential to keep long paths consistent. The difference is not significant on the two-segment tests: the revisit50 return moves by $-0.07$\dB and loop closure even gains 0.55\dB, because both paths stay near the real source frame and memory update is not necessary. On long paths, home PSNR falls from 15.41 to 14.19\dB and revisit LPIPS rises from 0.226 to 0.590 without write-back. Writing keyframes at estimated instead of commanded poses also hurts revisits (0.322, worse on 16 of 20 paths).

\noindent\textbf{How segments are joined.}
Without hand-off, a boundary changes the image $2.9{\times}$ as much as a step inside a segment; soft overlap alone brings this to $1.09{\times}$, and adding the refresh to $1.05{\times}$.

%% file: tab/journey.tex
\begin{table*}[t]
\centering
\scriptsize
\begin{minipage}[c]{0.50\textwidth}
\centering
\setlength{\tabcolsep}{3.2pt}
\begin{tabular}{@{}l c cc cc cc@{}}
\toprule
& Revisit & \multicolumn{2}{c}{Home} & \multicolumn{2}{c}{Boundaries} & \multicolumn{2}{c}{Camera} \\
\cmidrule(lr){2-2}\cmidrule(lr){3-4}\cmidrule(lr){5-6}\cmidrule(lr){7-8}
Method & LPIPS$\downarrow$ & PSNR$\uparrow$ & LPIPS$\downarrow$ & jump$\downarrow$ & ${>}2{\times}\downarrow$ & follow$\uparrow$ & rot.$\downarrow$ \\
\midrule
Fun-Camera~\cite{wanfun} & 0.535 & 9.79 & 0.716 & \textbf{1.05} & \textbf{2\%} & 82\% & $16.3^\circ$ \\
Spatia~\cite{spatia}   & 0.301 & 11.59 & 0.445 & 2.21 & 35\% & 87\% & $14.5^\circ$ \\
GEN3C~\cite{gen3c}     & 0.225 & 16.48 & 0.318 & 1.08 & \textbf{2\%} & \textbf{100\%} & $\mathbf{0.9^\circ}$ \\
\method                & \textbf{0.196} & \textbf{16.68} & \textbf{0.279} & \textbf{1.05} & \textbf{2\%} & \textbf{100\%} & $3.4^\circ$ \\
\bottomrule
\end{tabular}
\end{minipage}\hfill
\begin{minipage}[c]{0.47\textwidth}
\centering
\includegraphics[width=\linewidth]{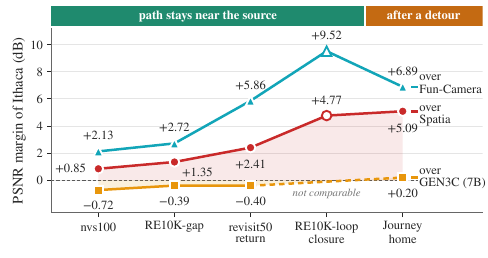}
\end{minipage}
\caption{\textbf{Results on \bench (left) and PSNR margin across protocols (right).} Left: Results on the 27 test paths. Best method is bolded. %
Right: margin of \method over Fun-Camera, Spatia and the 7B GEN3C, protocols ordered by distance from the source; open markers are loop closure, a different quantity, which is not compared for GEN3C.}
\label{tab:journey}\label{fig:margin}
\end{table*}

%% file: fig/journey_time.tex
\begin{figure}[t]
\centering
\includegraphics[width=\columnwidth]{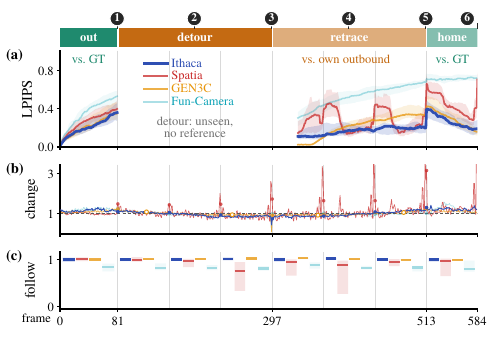}
\caption{\textbf{\bench over time.} Medians and interquartile ranges over the 27 test paths (seed 0); numbered stops as in \cref{fig:journey}. (a) LPIPS to ground truth on the out and home legs and to the model's own outbound frame on the retrace; (b) frame-to-frame change over its within-segment median, dots at boundaries (open: GEN3C's own boundaries); (c) share of the commanded rotation followed per segment.}
\label{fig:journey-time}
\end{figure}

%% file: tab/main.tex
\begin{table*}[t]
\centering
\footnotesize
\setlength{\tabcolsep}{3.1pt}\renewcommand{\arraystretch}{0.92}
\begin{tabular}{@{}l cc cc cc cc cc c@{}}
\toprule
& \multicolumn{2}{c}{RE10K-nvs100} & \multicolumn{2}{c}{RE10K-gap} & \multicolumn{2}{c}{revisit50 return} & \multicolumn{2}{c}{generated regions} & \multicolumn{2}{c}{RE10K-loop} & camera \\
\cmidrule(lr){2-3}\cmidrule(lr){4-5}\cmidrule(lr){6-7}\cmidrule(lr){8-9}\cmidrule(lr){10-11}\cmidrule(lr){12-12}
Method & PSNR$\uparrow$ & LPIPS$\downarrow$ & PSNR$\uparrow$ & LPIPS$\downarrow$ & PSNR$\uparrow$ & LPIPS$\downarrow$ & self-LPIPS$\downarrow$ & MemGain$\uparrow$ & \psnrc$\uparrow$ & \lpipsc$\downarrow$ & Rot$\downarrow$ \\
\midrule
Fun-Camera~\cite{wanfun} & 15.16 & 0.390 & 15.17 & 0.387 & 10.60 & 0.611 & 0.212 & 0.130 & 10.27 & 0.663 & 3.10 \\
ViewCrafter~\cite{viewcrafter} & 15.53 & 0.376 & -- & -- & 12.28 & 0.578 & 0.194 & 0.191 & -- & -- & 2.01 \\
FlexWorld~\cite{flexworld} & \cellcolor{p3}16.49 & 0.330 & -- & -- & \cellcolor{p3}14.72 & 0.402 & 0.132 & 0.378 & -- & -- & \cellcolor{p3}1.63 \\
Spatia~\cite{spatia} & 16.44 & \cellcolor{p3}0.324 & \cellcolor{p3}16.54 & \cellcolor{p3}0.300 & 14.05 & \cellcolor{p3}0.371 & \cellcolor{p3}0.111 & \cellcolor{p3}0.471 & \cellcolor{p3}15.02 & \cellcolor{p3}0.289 & 2.00 \\
\textcolor{acc}{\textbf{\method}} w/o hand-off & \cellcolor{p2}17.24\std{0.14} & \cellcolor{p2}0.271 & \cellcolor{p2}17.89\std{0.13} & \cellcolor{p2}0.257 & \cellcolor{p2}16.39\std{0.07} & \cellcolor{p2}0.303 & \cellcolor{p2}0.082 & \cellcolor{p2}0.523 & \cellcolor{p2}19.47\std{0.32} & \cellcolor{p2}0.157 & \cellcolor{p2}1.40 \\
\textcolor{acc}{\textbf{\method}} & \cellcolor{p2}17.29\std{0.15} & \cellcolor{p2}0.270 & \cellcolor{p2}17.89\std{0.13} & \cellcolor{p2}0.257 & \cellcolor{p2}16.46\std{0.05} & \cellcolor{p2}0.302 & \cellcolor{p2}0.078 & \cellcolor{p2}0.524 & \cellcolor{p2}19.79\std{0.20} & \cellcolor{p2}0.150 & \cellcolor{p1}\textbf{1.17} \\
\midrule
GEN3C~\cite{gen3c} (7B) & \cellcolor{p1}\textbf{18.01} & \cellcolor{p1}\textbf{0.261} & \cellcolor{p1}\textbf{18.28} & \cellcolor{p1}\textbf{0.250} & \cellcolor{p1}\textbf{16.86} & \cellcolor{p1}\textbf{0.287} & \cellcolor{p1}\textbf{0.041} & \cellcolor{p1}\textbf{0.563} & \cellcolor{p1}\textbf{26.40} & \cellcolor{p1}\textbf{0.095} & \cellcolor{p2}1.18 \\
\bottomrule
\end{tabular}
\caption{\textbf{Comparison on the RealEstate10K protocols.} Shading: first, second and third per column, each \method row ranked on its own; --: not run; self-LPIPS, MemGain and Rot (degrees) are measured on the revisit50 return. \method results are the mean of three sampling seeds with standard deviations. GEN3C is a 7B model at $1280{\times}704$. %
}
\label{tab:main}
\end{table*}

%% file: tab/membenchmarks.tex
\begin{table*}[t]
\centering
\scriptsize
\renewcommand{\arraystretch}{0.92}
\setlength{\tabcolsep}{1.5pt}
\resizebox{\textwidth}{!}{%
\begin{tabular}[t]{@{}l c ccccc@{}}
\toprule
& & \multicolumn{5}{c}{\textbf{(a)} R2M-Bench, NMR$\uparrow$} \\
\cmidrule(lr){3-7}
Method & Size & App. & Scene & Obj. & Geo. & Overall \\
\midrule
\textcolor{gray}{WonderWorld (3D)} & \textcolor{gray}{--} & \textcolor{gray}{2.732} & \textcolor{gray}{1.152} & \textcolor{gray}{1.270} & \textcolor{gray}{1.149} & \textcolor{gray}{1.576} \\
\midrule
\textcolor{acc}{\textbf{\method}} ($g{=}2$) & 5B & \cellcolor{p2}1.021 & \cellcolor{p1}\textbf{0.783} & \cellcolor{p2}0.730 & \cellcolor{p1}\textbf{0.547} & \cellcolor{p1}\textbf{0.770} \\
\midrule
DreamX-World-Memo & 5B & \cellcolor{p1}\textbf{1.036} & \cellcolor{p2}0.685 & \cellcolor{p3}0.712 & \cellcolor{p2}0.444 & \cellcolor{p2}0.719 \\
\midrule
\textcolor{acc}{\textbf{\method}} ($g{=}3$) & 5B & \cellcolor{p2}0.957 & \cellcolor{p1}\textbf{0.724} & 0.653 & \cellcolor{p1}\textbf{0.495} & \cellcolor{p2}0.707 \\
\textcolor{acc}{\textbf{\method}} ($g{=}5$) & 5B & \cellcolor{p2}0.881 & \cellcolor{p2}0.672 & 0.619 & \cellcolor{p2}0.432 & \cellcolor{p2}0.651 \\
\midrule
HY-WorldPlay & 8B & \cellcolor{p3}0.414 & \cellcolor{p3}0.650 & 0.677 & \cellcolor{p3}0.366 & \cellcolor{p3}0.527 \\
Matrix-Game 3.0 & 5B & 0.233 & 0.440 & \cellcolor{p1}\textbf{0.734} & 0.306 & 0.428 \\
Lyra-2 & 14B & 0.292 & 0.407 & 0.390 & 0.208 & 0.324 \\
LingBot-World-2-Fast & 14B & 0.129 & 0.084 & 0.212 & 0.066 & 0.123 \\
LingBot-World-Fast & 14B & 0.053 & 0.085 & 0.186 & 0.071 & 0.099 \\
SANA-WM & 2.6B & 0.072 & $-$0.012 & 0.005 & 0.011 & 0.019 \\
\bottomrule
\end{tabular}\hspace{1.4em}%
\begin{tabular}[t]{@{}l c c c c c c c c c c c@{}}
\toprule
\textbf{(b)} WorldMemBench & \multicolumn{2}{c}{Quality} & \multicolumn{2}{c}{Human} & \multicolumn{2}{c}{Object} & \multicolumn{3}{c}{Environment} & \multicolumn{2}{c}{Camera RPE} \\
\cmidrule(lr){2-3}\cmidrule(lr){4-5}\cmidrule(lr){6-7}\cmidrule(lr){8-10}\cmidrule(lr){11-12}
Method & Imag.$\uparrow$ & Aes.$\uparrow$ & ID$\uparrow$ & App.$\uparrow$ & App.$\uparrow$ & Geo.$\uparrow$ & Vis.$\uparrow$ & Depth$\uparrow$ & Rec.$\uparrow$ & Tr.$\downarrow$ & Rot.$\downarrow$ \\
\midrule
HY-WorldPlay & 0.659 & 0.527 & \cellcolor{p1}\textbf{0.828} & \cellcolor{p1}\textbf{0.830} & \cellcolor{p1}\textbf{0.879} & \cellcolor{p2}0.761 & \cellcolor{p1}\textbf{0.947} & \cellcolor{p1}\textbf{0.905} & \cellcolor{p1}\textbf{0.619} & 0.609 & \cellcolor{p2}0.417 \\
\midrule
\textcolor{acc}{\textbf{\method}} ($g{=}5$) & 0.613 & \cellcolor{p2}0.542 & 0.531 & \cellcolor{p3}0.752 & \cellcolor{p2}0.788 & \cellcolor{p1}\textbf{0.782} & \cellcolor{p2}0.858 & \cellcolor{p2}0.861 & \cellcolor{p2}0.457 & 0.694 & \cellcolor{p3}0.450 \\
\textcolor{acc}{\textbf{\method}} ($g{=}3$) & 0.579 & 0.525 & \cellcolor{p2}0.550 & \cellcolor{p3}0.726 & \cellcolor{p2}0.821 & \cellcolor{p1}\textbf{0.816} & \cellcolor{p2}0.868 & \cellcolor{p2}0.870 & \cellcolor{p2}0.500 & 0.629 & \cellcolor{p2}0.420 \\
\textcolor{acc}{\textbf{\method}} ($g{=}2$)$^{\ddagger}$ & 0.563 & 0.506 & 0.492 & \cellcolor{p3}0.704 & \cellcolor{p2}0.777 & \cellcolor{p1}\textbf{0.782} & \cellcolor{p2}0.813 & \cellcolor{p2}0.810 & \cellcolor{p3}0.419 & \cellcolor{p2}0.559 & \cellcolor{p1}\textbf{0.404} \\
\midrule
Evoke & 0.670 & 0.533 & \cellcolor{p2}0.550 & \cellcolor{p2}0.762 & \cellcolor{p3}0.710 & \cellcolor{p3}0.651 & 0.762 & \cellcolor{p3}0.730 & 0.400 & 0.838 & 0.573 \\
Matrix-Game-3 & 0.680 & 0.510 & 0.483 & 0.502 & 0.612 & 0.518 & \cellcolor{p3}0.782 & 0.611 & \cellcolor{p3}0.423 & \cellcolor{p1}\textbf{0.424} & 0.554 \\
LingBot-World-v2 & \cellcolor{p3}0.683 & \cellcolor{p3}0.534 & \cellcolor{p3}0.534 & 0.645 & 0.564 & 0.506 & 0.694 & 0.517 & 0.253 & \cellcolor{p3}0.565 & \cellcolor{p3}0.439 \\
LingBot-World & 0.671 & \cellcolor{p1}\textbf{0.545} & 0.393 & 0.661 & 0.448 & 0.418 & 0.728 & 0.680 & 0.364 & 0.575 & 0.637 \\
YUME & \cellcolor{p1}\textbf{0.713} & 0.533 & 0.298 & 0.551 & 0.531 & 0.449 & 0.682 & 0.676 & 0.347 & 0.853 & 0.529 \\
DreamX-World & \cellcolor{p2}0.686 & \cellcolor{p2}0.537 & 0.286 & 0.556 & 0.569 & 0.491 & 0.610 & 0.419 & 0.105 & 1.139 & 0.928 \\
SANA-WM & 0.542 & 0.434 & 0.134 & 0.251 & 0.328 & 0.314 & 0.537 & 0.668 & 0.367 & 0.771 & 0.464 \\
Matrix-Game-3.5 & 0.603 & 0.429 & 0.019 & 0.043 & 0.471 & 0.457 & 0.620 & 0.645 & 0.390 & 1.018 & 0.837 \\
\bottomrule
\end{tabular}}
\caption{\textbf{Memory benchmarks}: (a) R2M-Bench (official test set; Overall is the mean of the four automatically scored families) and (b) WorldMemBench (rows sorted by mean rank). Shading: first, second and third video model per column, each \method row ranked on its own; $g$: text guidance. $^{\ddagger}$Scored on all three paths of each category. }%
\label{tab:membench}\label{tab:wmb}
\end{table*}

%% file: tab/ablations.tex
\begin{table*}[t]
\centering
\scriptsize
\renewcommand{\arraystretch}{0.9}
\begin{minipage}[t]{0.40\textwidth}
\centering
\setlength{\tabcolsep}{2.6pt}
\begin{tabular}[t]{@{}lcccc@{}}
\toprule
\textbf{(a)} Memory payload & \multicolumn{2}{c}{\psnrcov$\uparrow$} & \multicolumn{2}{c}{\degge$\uparrow$} \\
\midrule
\multicolumn{5}{@{}l}{\textit{One payload (RE10K-gap)}} \\
RGB (Spatia-style)             & \multicolumn{2}{c}{18.62} & \multicolumn{2}{c}{16.47} \\
VAE latent (LSM-style)         & \multicolumn{2}{c}{17.43} & \multicolumn{2}{c}{15.77} \\
features, 1 point per token    & \multicolumn{2}{c}{16.92} & \multicolumn{2}{c}{14.97} \\
features, 16 points per token  & \multicolumn{2}{c}{\textbf{19.00}} & \multicolumn{2}{c}{\textbf{17.08}} \\
\midrule
\multicolumn{5}{@{}l}{\textit{With reference frames}} \\
RGB                            & \multicolumn{2}{c}{18.29} & \multicolumn{2}{c}{16.00} \\
features                       & \multicolumn{2}{c}{18.66} & \multicolumn{2}{c}{16.50} \\
RGB + features                 & \multicolumn{2}{c}{\textbf{19.01}} & \multicolumn{2}{c}{\textbf{16.93}} \\
\midrule
\textit{Final recipe} & ret.$\uparrow$ & home$\uparrow$ & home$\downarrow$ & rev.$\downarrow$ \\
RGB                            & 15.27 & 16.13\std{0.21} & 0.301 & 0.238 \\
RGB + features (\method)       & \textbf{16.41} & \textbf{16.65}\std{0.12} & \textbf{0.279} & \textbf{0.204} \\
\bottomrule
\end{tabular}
\end{minipage}\hfill
\begin{minipage}[t]{0.56\textwidth}
\centering
\setlength{\tabcolsep}{4pt}
\begin{tabular}[t]{@{}l cc ccc@{}}
\toprule
& \multicolumn{2}{c}{Two segments} & \multicolumn{3}{c}{\bench (dev.\ split)} \\
\cmidrule(lr){2-3}\cmidrule(lr){4-6}
\textbf{(b)} Change from full & $\Delta$PSNR & $\Delta$\psnrc & home & rev.\ (n) & jump \\
\midrule
full                       & --        & --        & 15.41 & .226 & 1.05 \\
\midrule
\multicolumn{6}{@{}l}{\textit{Reading (\cref{sec:splat})}} \\
no reference frames        & $-1.91$ & $-6.93$ & 10.48 & .480 (20) & 1.08 \\
\midrule
\multicolumn{6}{@{}l}{\textit{Writing (\cref{sec:writer})}} \\
no write-back              & $-0.07$ & $+0.55$ & 14.19 & .590 (20) & 1.48 \\
estimated pose             & $+0.03$ & $+0.30$ & 15.20 & .322 (16) & 1.23 \\
\midrule
\multicolumn{6}{@{}l}{\textit{Hand-off (\cref{sec:handoff})}} \\
no soft overlap            & $-0.07$ & $-0.38$ & 14.68 & .292 (16) & 2.03 \\
no refresh                 & $-0.03$ & $-0.11$ & 15.26 & .253 (11) & 1.09 \\
\bottomrule
\end{tabular}
\end{minipage}
\caption{\textbf{Ablations.} \textbf{(a) Memory design}: PSNR on source-covered pixels (\psnrcov) and on views rotated ${\ge}15^\circ$ from the nearest source; bottom block: revisit50 return PSNR (ret., seed 0) and, on the 27 test paths, home PSNR, home LPIPS and revisit LPIPS (subscript: std over sampling seeds). \textbf{(b) Inference}, one change at a time: change in revisit50 return PSNR and RE10K-loop \psnrc; \bench home PSNR, revisit LPIPS (n: paths on which the full model is better) and boundary jump.}
\label{tab:payload}\label{tab:pipeline}\label{tab:ablations}
\end{table*}

%% file: sec/6_conclusion.tex
\section{Conclusions}
\label{sec:conclusion}
\label{sec:limitations}

We presented \method, a video world model built around a geometry-aware 3D memory that it both reads and writes. Each point of the memory carries RGB and a feature of a geometry foundation model. Generated keyframes are written back at the commanded poses, only into regions the memory does not yet cover. The effectiveness of this design is measured with \bench, a long-horizon generation benchmark with revisiting trajectory. The proposed memory design halves the revisit error on \bench compared to a no-memory baseline, and returns home 5.1\dB closer to the ground truth than the closest prior 3D-memory model, matching a larger 7B model while generating each output pixel about $1.8{\times}$ faster. \method also outperforms recent baselines on RealEstate10K, ranks first among video models on R2M-Bench, and second on WorldMemBench.

\noindent\textbf{Limitations.}
The current design does not model dynamics of stored memory points: every point of the memory stays where it was first observed. Maintaining a dynamic field, such as 4D Gaussians~\cite{fourdgs}, is future work.
Due to limited compute resources, \method is also trained only on RealEstate10K at 480p and inherits the depth error of a frozen \vggto. Further engineering effort can be done to explore a larger backbone and higher-resolution training to improve camera control precision and per-frame image quality.

%% file: sec/7_llm.tex
    \section*{LLM Usage Statement}
We used Claude (Anthropic), a large language model, through a coding-assistant interface, in two parts of this work.
\emph{Engineering.}
It wrote and modified code under our direction: data preprocessing, training and inference scripts, wrappers that run the public baselines with their released code and weights, the evaluation and scoring scripts, job scheduling and monitoring on our GPU machine, and the scripts that draw the figures and tables.
It also launched and monitored runs, including the ablation runs, from configurations we specified.
Every reported number is produced by these scripts; we checked the protocols, the code that produces the reported numbers, and the results.
\emph{Writing.}
It drafted and edited parts of the text, captions and supplement, and checked bibliography entries against their arXiv records; we revised the text and take responsibility for all of it.
The research questions, the method, the experimental design and the conclusions are ours.
No LLM output is reported as data, and the figures show only real frames, renderings of our memory and outputs of the evaluated video models.